\documentclass[11pt,letterpaper]{article}
\usepackage[textwidth=6.08in,textheight=9.04in,top=1in,headheight=15pt,headsep=18pt,footskip=26pt]{geometry}
\usepackage[T1]{fontenc}
\usepackage{lmodern,microtype}
\usepackage{amsmath,amssymb,amsthm,booktabs,graphicx,xcolor,tikz}
\usetikzlibrary{arrows.meta,plotmarks}
\usepackage{caption,fancyhdr,titlesec}
\usepackage[numbers,sort&compress]{natbib}
\usepackage{url,needspace}
\usepackage[hidelinks,
pdftitle={How Programmable Is a Neural Network? A Theory of Sparse Weight Editing},pdfsubject={A Theory of Sparse Weight Editing},pdfauthor={Zixi Wang, Houru Jiang}]{hyperref}
\usepackage{bookmark}
\newtheoremstyle{result}{9pt}{7pt}{\normalfont}{}{\bfseries}{.}{.5em}{}
\theoremstyle{result}
\newtheorem{theorem}{Theorem}[section]

\newtheorem{proposition}[theorem]{Proposition}
\newtheorem{corollary}[theorem]{Corollary}
\theoremstyle{result}
\newtheorem{definition}[theorem]{Definition}

\titleformat{\section}{\Large\bfseries}{\thesection}{.5em}{}
\titleformat{\subsection}{\large\bfseries}{\thesubsection}{.5em}{}
\titleformat{\paragraph}[runin]{\bfseries}{}{0pt}{}
\titlespacing*{\section}{0pt}{18pt plus 3pt minus 2pt}{8pt}
\titlespacing*{\subsection}{0pt}{14pt plus 2pt}{6pt}
\titlespacing*{\paragraph}{0pt}{8pt plus 1pt}{.55em}
\newcommand{\paperauthors}{%
  {\large Zixi Wang\textsuperscript{1}\qquad
   Houru Jiang\textsuperscript{2}\par}
  \vspace{4pt}
  {\small
   \textsuperscript{1}\'Ecole polytechnique f\'ed\'erale de Lausanne (EPFL), 1015 Lausanne, Switzerland\par
   \textsuperscript{2}Jinan University, Guangzhou, China\par}}
\newcommand{\paperheading}{%
\begingroup\centering
{\LARGE\bfseries How Programmable Is a Neural Network?\par}
\vspace{4pt}
{\Large A Theory of Sparse Weight Editing\par}
\vspace{13pt}
\paperauthors
\endgroup\vspace{11pt}}
\begin{document}
\paperheading
\thispagestyle{plain}
\suppressfloats[t]
\begin{abstract}
Two networks can make exactly the same predictions and still differ in what a single weight change can achieve. We compare the best \(k\) writes before and after reparameterization, holding fixed the size of the update and the allowed change in protected behavior. The gain depends on how many original weights the writes can reach together. We give a sharp bound for grouped-query attention and solve the inverse problem for a single weight vector with a positive definite feature Gram matrix. With unrestricted rotations, two cleared coordinates suffice whenever any frozen least-squares preparation can accommodate a prescribed update. Experiments on Qwen2.5-0.5B reveal a trade-off. Clearing low-variance directions usually preserves more of the old response, yet often leaves less room for the requested change. The advantage of adapting the basis to a request also shrinks sharply on unseen text.
\end{abstract}

\section{Introduction}\label{sec:intro}

Suppose we can change just one number in a neural network. Which number should we choose? One instinct is to find a weight we can erase with little effect on the network. But if the network barely responds when we erase that weight, how much will it respond when we write something new?

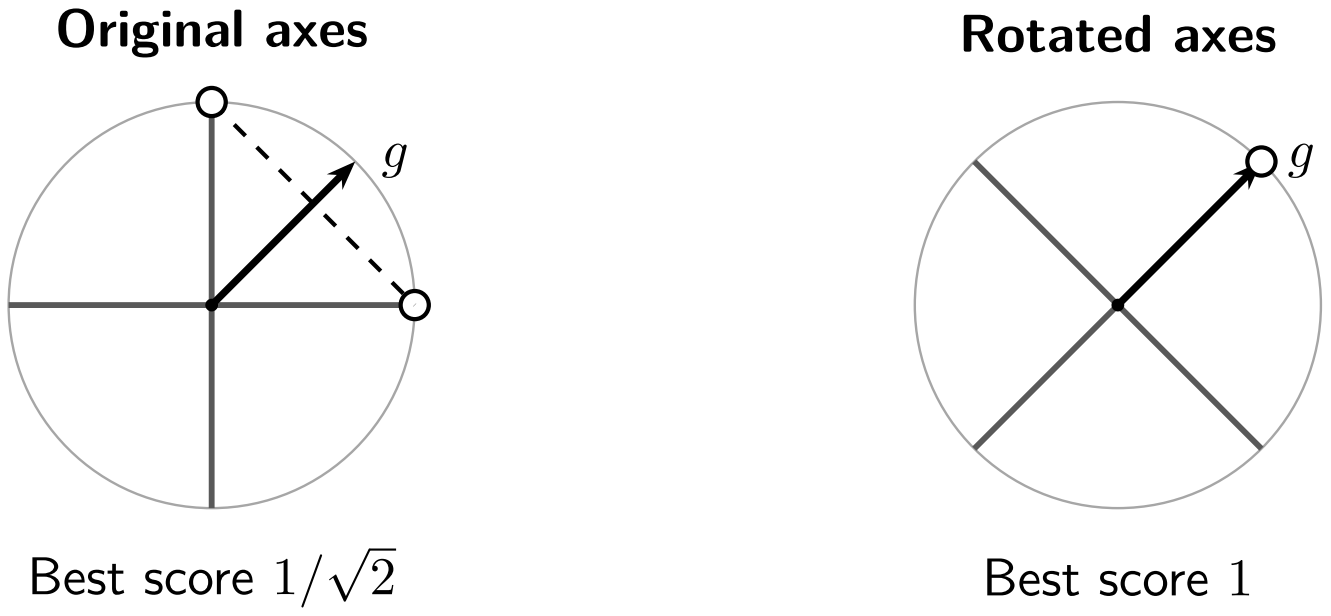
\begin{figure}[!ht]
\centering
\begin{tikzpicture}[x=1.11cm,y=1.11cm,font=\small\sffamily]
\foreach \x/\name/\v/\a in {0/Original axes/{1/\sqrt{2}}/0,5.4/Rotated axes/{1}/45}{
 \begin{scope}[shift={(\x,0)}]
 \node[font=\sffamily\bfseries\small,black] at (0,1.62){\name};
 \draw[black!35,line width=.45pt] (0,0) circle (1.21);
 \foreach \s in {0,90}{
   \draw[black!65,line width=1.1pt] (\a+\s:1.21)--(\a+\s+180:1.21);}
 \draw[black,line width=1.35pt,-{Stealth[length=1.9mm]}] (0,0)--(45:1.21);
 \node[right,black] at (.89,.86){$g$};
 \draw[black,fill=white,thick] (\a:1.21) circle (2.65pt);
 \fill[black] (0,0) circle (1.2pt);
 \node[black] at (0,-1.62){Best score \(\v\)};
 \end{scope}
}
\draw[black,thick,dashed] (0,1.21)--(1.21,0);
\draw[black,fill=white,thick] (0,1.21) circle (2.65pt);
\end{tikzpicture}
\caption{One write, two choices of coordinates. The arrow gives the target direction. A single write can move along either axis up to the unit circle. Open circles mark the best choices. The dashed line joins points with equal score.}
\label{fig:intro}
\end{figure}

Consider two weights. A change \(x=(x_1,x_2)\) earns a score of \((x_1+x_2)/\sqrt 2\). With a unit step along either coordinate, the best score is \(1/\sqrt{2}\). Now rotate the coordinates by \(45^\circ\). A single write can move both original weights together and earn a score of one (Figure~\ref{fig:intro}).

The rotation can leave every prediction unchanged. In a network \(f(x)=W_2W_1x\), replace the two matrices by \(QW_1\) and \(W_2Q^\top\) for an orthogonal \(Q\). The two rotations cancel in the forward pass. They no longer cancel when we ask which directions a single weight can change.

For example, let \(h=W_1x\). Increasing one output by changing a single entry of its row in \(W_2\) by at most one earns at most \(\|h\|_\infty\). Aligning a coordinate with \(h\) raises the attainable score to \(\|h\|_2\). If \(h\) has \(d\) equally large nonzero entries, the gain is \(\sqrt d\). The two-dimensional example is the case \(d=2\).

\paragraph{The comparison.}
NeuroCRISPR studies the cost of freeing channels and the dimension of the corrections available under exact preservation \citep{neurocrispr}. We ask a quantitative question. Given the same step size and the same tolerance for disturbing protected behavior, how much more can we accomplish than the best \(k\) entries in the original network? We let the original editor choose its entries separately for every request.

\paragraph{What determines the gain?}
The rotation in Figure~\ref{fig:intro} lets one number move two weights. In a network, several writes can reach the same weights. Theorem~\ref{thm:gain} bounds the gain by counting the original coordinates they reach \emph{together} and accounting for any damage left by preparation. For grouped-query attention this count yields an exact saturation law (Theorem~\ref{thm:gqa}).

\paragraph{Which weights are worth clearing?}
We turn the problem around and start with a desired update. For one weight vector, a single cleared coordinate can expose that direction at minimum initial cost. A second can reduce the damage after the write. Under the assumptions of Theorem~\ref{thm:price}, two suffice whenever the update is feasible.

The distinction matters in practice. On Qwen2.5-0.5B, all 16,128 full gradient steps we tested passed the initial cost test. Only 7,957 met the final budget. We then follow edits through the rest of the network to see how much of the predicted gain reaches unseen text.

\section{What counts as a write?}\label{sec:setup}

We use a row of a weight matrix as a running example. A \emph{write} changes one stored scalar. An editor with \(k\) writes can choose up to \(k\) entries in the row and set their increments jointly. We call the chosen set a \emph{mask}.

More generally, fix an inference network \(f_\theta\) and a domain of \(p\) distinct stored scalars. Count shared storage once. A direct edit \(x\in\mathbb R^p\) changes only these scalars. Let \(\Delta T(x)\) be the improvement in a target score and \(\Delta G(x)\ge0\) the cost of changing protected behavior. Both vanish at the original network. We allow
\begin{equation}\label{eq:direct}
 \|x\|_0\le k,\qquad \|x\|_2\le R,\qquad \Delta G(x)\le B.
\end{equation}
The three constraints bound the number of writes, the size of the update, and the damage to protected behavior, respectively. We take \(1\le k\le p\).

\paragraph{Preparation.}
A \emph{preparation} \(a\) changes the parameters to \(\theta_a\) and designates the writable entries. A write \(z\) then gives \(\theta_a+z\). We measure the resulting score \(\Delta T_a(z)\) and cost \(\Delta G_a(z)\) relative to the original network. This lets us charge any initial damage \(\Delta G_a(0)\) to the preparation. We specify the allowed preparations and any separate cap on initial damage before making the comparison.

\begin{definition}[Editing value and gain]\label{def:gain}
Let \(V_0\) be the supremum of \(\Delta T(x)\) subject to \eqref{eq:direct}. Let \(V_1\) be the supremum of \(\Delta T_a(z)\) with \(\|z\|_0\le k\), write radius at most \(R\) in the specified metric, and \(\Delta G_a(z)\le B\). For fixed \(a\) denote this value by \(V_a\). Then \(V_1=\sup_a V_a\) over the declared family, possibly a singleton. When \(V_0>0\) define \(\Gamma_k=V_1/V_0\).
\end{definition}

For a fixed preparation the \emph{incremental} score of the write is \(\Delta T_a(z)-\Delta T_a(0)\). Adding back the preparation score gives the total change. A fixed preparation can lose to the original editor or leave the feasible set empty, in which case its supremum is \(-\infty\). A family including unrestricted direct editing always attains at least \(V_0\).

\paragraph{When the basis is chosen.}
Rotating a row after seeing the target can encode the update in the basis itself. A basis fixed in advance must serve every request. We distinguish these policies throughout. In both cases \(k\) counts writes after preparation. Building and applying a rotation, storing a checkpoint and communicating indices are separate costs.

\begin{table}[!htb]
\centering
\caption{Four ways to spend \(k\) writes. Coverage counts how many original entries can change together. Inference cost refers to extra work after preparation.}
\label{tab:policies}
\small\setlength{\tabcolsep}{5pt}
\begin{tabular*}{\textwidth}{@{\extracolsep{\fill}}lllll@{}}
\toprule
Policy & Initial cost & Coverage & Initial state & Inference cost\\
\midrule
Original mask & \(0\) & \(k\) & Any & None\\
Absorption & \(w^\top S w\) & \(\le k\) & Cleared & None\\
Rotation & \(0\) & \(\le\widehat D_k\) & Optional & None if folded\\
Low-rank factors & \(0\) & \(\le p\) & Zero update & Until merged\\
\bottomrule
\end{tabular*}
\end{table}

Table~\ref{tab:policies} also covers updates that can be merged into an existing weight matrix. For example, initialize a low-rank update \(DC\) with \(D=0\) \citep{lora}. Each changed row requires at least one write in \(D\). Thus \(k\) writes can affect at most \(k d_{\rm in}\) original entries for a matrix with \(d_{\rm in}\) columns, even when both factors change. We count writes in both factors and measure the radius after merging.

\subsection{The cost of freeing a block}\label{sec:prep}

Suppose one output of a linear layer has response \(K v+U w\) on a protected sample. The columns of \(K\) are retained features and those of \(U\) correspond to weights we want to clear. We absorb sample weights into the rows. Clearing \(w\) and compensating with the retained columns is a least-squares problem. This is the linear absorption step in NeuroCRISPR \citep{neurocrispr}. It is also related to compensating for deleted weights under quadratic loss \citep{obs}. We ask what the residual of this operation implies for the \emph{next} edit.

\begin{proposition}[Clearing and refilling]\label{prop:schur}
Let \(E=(I-KK^\dagger)U\), \(S=E^\top E\), and \(e=Ew\). With unrestricted compensation on \(K\), the minimum squared discrepancy after clearing is
\[
 q_0=\|e\|^2=w^\top S w.
\]
Here \(S\) is the generalized Schur complement of \(K^\top K\) in the joint feature Gram matrix. Freeze an optimal compensator and write \(z\) at the cleared addresses. The final cost against the original response is
\begin{equation}\label{eq:refill}
 q(z)=q_0+\|Uz\|^2-2z^\top S w .
\end{equation}
Both signs meet budget \(B\) exactly when
\[
 \|Uz\|^2 + 2|z^\top S w|\le B-q_0.
\]
\end{proposition}

The cross term measures how much of the missing response the write restores. Writing in the opposite direction compounds the damage. This makes two writes of the same size cost different amounts. Appendix~\ref{app:schur} derives the identity.

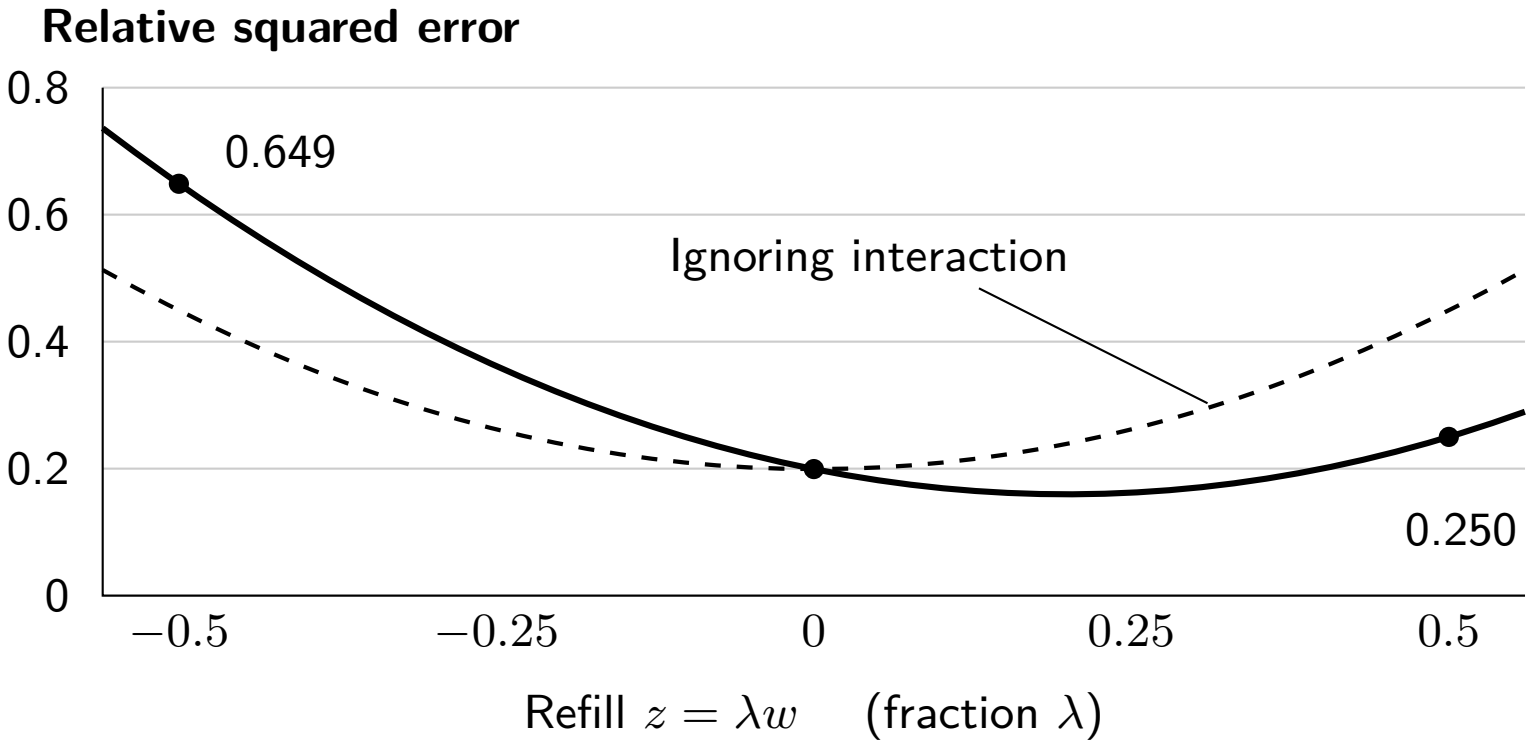
\begin{figure}[!htb]
\centering
\begin{tikzpicture}[x=8.4cm,y=4.2cm,font=\sffamily\footnotesize]
\foreach \y/\txt in {0/0,.2/0.2,.4/0.4,.6/0.6,.8/0.8}{
 \draw[black!20] (-.56,\y)--(.56,\y);
 \node[anchor=east] at (-.57,\y){\txt};}
\draw[black] (-.56,.8)--(-.56,0)--(.56,0);
\foreach \x/\txt in {-.5/{-0.5},-.25/{-0.25},0/{0},.25/{0.25},.5/{0.5}}{
 \node[below] at (\x,0){\(\txt\)};}
\node at (0,-.19){Refill \(z=\lambda w\) \quad (fraction \(\lambda\))};
\node[anchor=west,black] at (-.625,.89){\textbf{Relative squared error}};
\draw[black,dashed,thick,domain=-.56:.56,samples=45] plot (\x,{\x*\x+.199308});
\draw[black,line width=1.15pt,domain=-.56:.56,samples=45] plot (\x,{\x*\x+.199308*(1-2*\x)});
\foreach \x/\y in {-.5/.648616,0/.199308,.5/.25}{
 \fill[black] (\x,\y) circle (1.9pt);}
\node[right,black] at (-.48,.70){0.649};
\node[left,black] at (.57,.105){0.250};
\node[right,black] at (-.13,.53){Ignoring interaction};
\draw[black,thin] (.13,.484)--(.31,.303);
\end{tikzpicture}
\caption{Reversing a refill raises its cost from 0.250 to 0.649. The solid curve includes the interaction in \eqref{eq:refill}. Errors are summed across 14 separate head trials on 128 Qwen contexts and normalized by the error of clearing alone.}
\label{fig:schur}
\end{figure}

On one output row of Qwen2.5-0.5B \citep{qwen25} we cleared 16 entries per head in separate trials, refitting the remaining 48. With 32 calibration contexts the fit was numerically exact, yet on 128 other contexts its squared error was \(1.54\) times that of clearing without compensation. On the 128-context calibration panel, writing back half the deleted weights incurred relative error \(0.250\). Reversing the write raised it to \(0.649\) (Figure~\ref{fig:schur}).

\section{A common bound for prepared edits}\label{sec:theory}

Imagine that 64 writes can reach all 896 entries in a row. Split the resulting update into 14 pieces of 64 entries each. The original editor can choose any one piece and scale it to fit the budget. How much can it lose by taking only the best piece? With an exact rotation and a unit radius as the only active constraint on size, the answer is at most a factor of \(\sqrt{14}\).

Protection makes the comparison harder. The pieces may cancel one another on protected inputs, so a single piece can cost more than the whole update. Clearing weights can also leave an error that the write partially repairs. We account for both effects below.

\paragraph{Common response model.}
The direct problem has a linear objective and quadratic guard
\begin{equation}\label{eq:local}
 \Delta T(x)=g^\top x,\quad \Delta G(x)=\|Ax\|^2,\quad
 H=A^\top A\preceq\Lambda I.
\end{equation}
For a prepared writer, assume each write admits a representative \(x=\phi_a(z)\) in the original domain, with \(\phi_a(0)=0\), such that
\begin{equation}\label{eq:common}
\begin{aligned}
 \Delta T_a(z)&=t_a+g^\top x,\qquad t_a=\Delta T_a(0),\\
 \Delta G_a(z)&=\|Ax-e_a\|^2 .
\end{aligned}
\end{equation}
The residual \(e_a\) is the response lost in preparation, with \(q_0=\|e_a\|^2\). The common \(g,A\) describe how an increment affects the target and the protected responses. This model is exact for fixed features and common linear readouts. For likelihood and Fisher cost we use it locally. Applying it after a change to the downstream map requires checking that the same response representation still holds.

\paragraph{Joint support and scale.}
Let \(\widehat D_k\) bound the support size of every incremental \(x\) from at most \(k\) writes. For linear pullbacks \(x=Pz\), set
\begin{equation}\label{eq:joint}
 D_k=\max_{P,\ |J|\le k}
 \left|\bigcup_{j\in J}\operatorname{supp}(Pe_j)\right|,\quad h=D_1 .
\end{equation}
The union counts each original weight once, even if several writes reach it. All columns in a union come from the same preparation. Generic coefficients attain the union size before imposing the guard. We can therefore take \(\widehat D_k=D_k\) or use an upper bound that is easier to compute.

Write \(\|x\|\le\kappa R\). We set \(\kappa=1\) for matched physical radii throughout the experiments. We keep \(\kappa>0\) explicit to expose a possible change of units.

\begin{theorem}[Gain after preparation]\label{thm:gain}
Assume \eqref{eq:local}--\eqref{eq:common} with \(R,B,\Lambda>0\). Fix \(a\). Take any linear subspace \(L\) containing all its incremental responses \(Ax\). Decompose \(e_a=e_L+e_\perp\) along \(L\) and \(L^\perp\). If \(b_\perp=\|e_\perp\|^2>B\), no write is feasible. Otherwise set
\begin{equation}\label{eq:eff}
\begin{aligned}
 B_{\rm eff}&=(\sqrt{B-b_\perp}+\|e_L\|)^2,\\
 \tau&=\min\{1,B/(\Lambda R^2)\},\\
 \eta&=\min\{\kappa^2,B_{\rm eff}/(\Lambda R^2)\},\\
 m_k&=\max\{1,\lceil\widehat D_k/k\rceil\}.
\end{aligned}
\end{equation}
The value \(V_a\) for this preparation satisfies
\begin{equation}\label{eq:shiftgain}
\boxed{\displaystyle
 V_a-t_a\le V_0
 \sqrt{\frac{(m_k-1)\kappa^2+\max\{\tau\kappa^2,\eta\}}{\tau}} .}
\end{equation}
For adaptive preparation, take the supremum of the total bounds including \(t_a\) over preparations with \(b_\perp\le B\).
\end{theorem}

The perpendicular residual spends \(b_\perp\) of the budget whatever we write. The parallel component can instead help a write in a favorable direction. When both signs of a write must fit, averaging their costs removes this advantage and replaces \(B_{\rm eff}\) by \(B-q_0\) for \(q_0\le B\).

\paragraph{Why the bound holds.}
Partition the increment into at most \(m_k\) pieces as in the row example. Scale each piece to fit both direct constraints. Its score is then at most \(V_0\). To recover the total score we must undo those scalings. A trace inequality bounds their combined cost using the protected response of the whole update. Appendix~\ref{app:shift} gives the proof and equality examples with a nonzero residual.

\paragraph{Metric distortion.}
If only the coordinate norm \(\|z\|\le R\) is controlled for \(x=Pz\), we may take \(\kappa=\max_{|J|\le k}\|P_{:J}\|_{\rm op}\le\sigma_{\max}(P)\) for a nonzero map. This follows by restricting \(P\) to each allowed mask. For \(P=cI\), \(c>1\), an inactive guard and \(k=1\), the gain is \(c\) solely because the physical radius grew. Constraining \(\|Pz\|\) instead eliminates this effect.

\subsection{Exact preparation as a sharp special case}
For input-independent equivalence we require
\begin{equation}\label{eq:pull}
 f_{\theta_a+z}= f_{\theta+\phi_a(z)}.
\end{equation}
Then \(t_a=0\) and \(e_a=0\) for observations of this function. At matched radius \(\kappa=1\) and \(\eta=\tau\). With a uniform support bound, Theorem~\ref{thm:gain} yields
\begin{equation}\label{eq:bound}
 V_1\le\sqrt{1+(m_k-1)/\tau}\,V_0.
\end{equation}
Let \(\Gamma_k^*\) denote the supremum of the local ratio over \(g\ne0\) and all \(0\preceq H\preceq\Lambda I\) with the domain, preparation family, \(R,B,\Lambda\) fixed. The following example proves sharpness when \(\widehat D_k=m_k k\) and a radius-\(R\) direction of constant nonzero magnitude on this support is available from a single preparation.

\paragraph{A sharp example.}
Normalize \(R=\Lambda=1\) and let \(u\) be that unit vector. Take \(g=u\) and
\begin{equation}\label{eq:sharp}
 H=I-(1-\tau)uu^\top .
\end{equation}
The prepared solution \(u\) earns one. A direct solution earning \(y\) needs squared norm at least \(m_k y^2\), hence costs at least \((m_k-1+\tau)y^2\). A scaled restriction to any \(k\) entries of the support of \(u\) attains both minima and the claimed ratio. Tightening protection can therefore increase the ratio solely by decreasing the direct value.

\begin{corollary}[Inactive protection]\label{cor:inactive}
For exact preparations at matched radius and \(\tau=1\),
\[
 V_1\le\sqrt{\max\{1,\widehat D_k/k\}}\,V_0 .
\]
An attainable vector of norm \(R\) with equal nonzero magnitudes on \(\widehat D_k\ge k\) entries gives equality for some target.
\end{corollary}

Indeed, the \(k\) largest gradient entries in a support of size \(D\ge k\) retain at least \(k/D\) of its squared energy. When protection is active, simply dropping the ceiling in \eqref{eq:bound} can fail (Appendix~\ref{app:fractional}).

\begin{corollary}[When coordinates cannot help]\label{cor:nogain}
For \(B,R>0\), take exact orthogonal changes at matched radius, all masks allowed, including the identity. Suppose the intersection of the radius ball and the guard ellipsoid is strictly convex. Then \(V_1=V_0\) for every gradient if and only if \(D_k=k\).
\end{corollary}

For \(D_k=k\), every prepared edit is direct. For larger \(D_k\), scale a direction with more than \(k\) nonzeros to the boundary. Strict convexity makes it the unique maximizer of a supporting linear functional, and the compact direct set omits it. Appendices~\ref{app:setup} and~\ref{app:gain} give the geometric comparison and details. At \(B=0\), let \(L\) span the \(k\)-sparse vectors in \(\ker H\). If a feasible prepared edit \(x\) lies outside \(L\), take \(g=x-\operatorname{proj}_L x\). Every feasible direct edit scores zero, whereas \(g^\top x=\|g\|^2>0\).

\subsection{What does a useful direction cost?}\label{sec:price}
The preceding bound compares writers given a preparation. We now reverse the question. For a prescribed physical increment \(x\), how much damage must we accept to make it writable from cleared entries?

Consider one weight vector \(\beta\in\mathbb R^p\) with fixed features \(X\) and \(H=X^\top X\succ0\). We may choose any orthogonal basis after seeing \(x\). A \emph{slot} is a coordinate we set to zero during preparation, including a coordinate that is already zero after rotation. Let \(S\) span the slots.

The frozen least-squares preparation in Proposition~\ref{prop:schur} gives the closest vector \(\beta-d\in S^\perp\) to \(\beta\) in the \(H\)-norm. We allow initial cost \(\|d\|_H^2\le C\). Refilling with \(x\in S\) earns \(g^\top x\) and must meet the final budget \(\|x-d\|_H^2\le B\).

The one-slot cost below is the Optimal Brain Surgeon saliency in a basis aligned with \(x\), using squared error without the factor \(1/2\) \citep{obs}. The second slot matters when the cheapest preparation fails the final test.

\begin{theorem}[Price of a direction and two-slot sufficiency]\label{thm:price}
Fix \(0<\|x\|\le R\). Over all clearing subspaces containing \(x\), the least initial cost is
\begin{equation}\label{eq:price}
 c(x)=\frac{(\beta^\top x)^2}{x^\top H^{-1}x}.
\end{equation}
One slot attains it with \(S=\operatorname{span}(x)\) and
\[
 d_0=\frac{\beta^\top x}{x^\top H^{-1}x}H^{-1}x .
\]
If any subspace meets both budgets for this \(x\), a subspace of dimension at most two does too, with exactly the same preparation change and final response.
\end{theorem}

\begin{proof}
Optimal absorption is characterized by
\[
 \beta-d\perp S,\qquad Hd\in S.
\]
The first condition gives \(x^\top d=x^\top\beta\). Thus
\[
 (\beta^\top x)^2
 =\big((H^{1/2}d)^\top H^{-1/2}x\big)^2
 \le \|d\|_H^2\,x^\top H^{-1}x .
\]
The vector \(d_0\) attains equality and satisfies both conditions for the line. Given any solution, replace \(S\) by \(\operatorname{span}(x,Hd)\). Both conditions survive, so strict convexity gives the same unique compensator.
\end{proof}

Why can a second slot help? It gives the compensator another direction in which to adjust the initial response. The refill itself still takes only one write if the first axis is aligned with \(x\). Appendix~\ref{app:frontier} gives a numerical example and an exact test for two slots.

\begin{corollary}[Total score of a full gradient step]\label{cor:net}
For \(g\ne0\) and \(R>0\), the only increment earning \(R\|g\|\) in the radius ball is \(x_*=Rg/\|g\|\). For any clearing subspace \(S\) containing \(x_*\), every preparation with \(\beta-d\in S^\perp\) yields the same total linear score
\begin{equation}\label{eq:net}
 g^\top(x_*-d)=R\|g\|-g^\top\beta .
\end{equation}
\end{corollary}
\begin{proof}
Equality in Cauchy--Schwarz fixes the step. Since \(g\in S\), orthogonality forces \(g^\top d=g^\top\beta\), which gives \eqref{eq:net}.
\end{proof}
The identity needs only the zero constraints. In the least-squares setting, the cheapest initial cost is \(c(g)\), independent of \(R\). Its relation to the total score is exact.
\[
 |g^\top d|=\sqrt{c(g)\,g^\top H^{-1}g}.
\]
The price determines the magnitude of the preparation's score change for a fixed metric and gradient. The signed contribution is \(-g^\top\beta\). If \(g^\top\beta\ge R\|g\|\), even the largest incremental score cannot yield a positive total for this step.

One slot suffices precisely when \(c(g)\le C\) and \(\|x_*-d_0\|_H^2\le B\), with \(d_0\) evaluated at \(x_*\).

\paragraph{When does cheaper mean weaker?}
Even without a final guard, the answer depends on the task. For \(H=I\), let \(P\) project orthogonally onto \(S\), with all its slots available for refilling. Then
\[
 q_0=\|P\beta\|^2,\qquad V_{\rm inc}=R\|Pg\|.
\]
With \(\beta=e_1\) in two dimensions and one slot, the same sweep of directions gives squared values \(R^2q_0\) for \(g=e_1\) and \(R^2(1-q_0)\) for \(g=e_2\). An isotropic task distribution gives constant expected squared value. None of these cases requires PCA.

More generally, for \(H=I\), \(p\ge2\), nonzero \(\beta,g\), and inactive final protection, let
\[
 a=\frac{|\beta^\top g|}{\|\beta\|\|g\|},\qquad
 u=\min\{a,\sqrt{C}/\|\beta\|\}.
\]
The best normalized incremental value allowing one or more slots with cost at most \(C\) is
\begin{equation}\label{eq:isofront}
 \frac{V^*(C)}{R\|g\|}
 = a u+\sqrt{(1-a^2)(1-u^2)} .
\end{equation}
Any nonzero feasible write obeys \(|\cos(x,\beta)|\le\sqrt C/\|\beta\|\) by \eqref{eq:price}, and a single slot realizes every such direction. For each cosine, align the orthogonal component with the corresponding part of \(g\). The resulting expression is the cosine of the angle difference. It increases up to \(a\), proving the formula. Relaxing a cap can only improve the optimum, even though ranking actual preparations by cost can give either ordering.

With the same assumptions on the metric and final guard, Proposition~\ref{prop:sharedprice} gives the optimal expected squared incremental value when the cleared subspace is fixed before observing the task gradient.

\section{From a computation graph to a bound}\label{sec:dag}

A rotation can spread a write across a row, a column, or both. To count the affected weights we can follow the data through the network without building the full matrix \(P\). Our PyTorch FX pass \citep{fx} does this on a typed directed acyclic graph (DAG). It tracks tensor shapes, operator semantics and shared storage for a specified family of transformations.

\paragraph{Propagating legal changes of basis.}
Consider an addition. If one input rotates, the other must use a compatible basis. A branch can therefore rule out a rotation that either path alone permits. The pass propagates such constraints along feature axes. Affine layers can absorb a dense rotation, a pointwise ReLU blocks it, and grouped convolutions restrict it to channel groups.

The learned weights can also matter. Equal normalization gains allow rotations within their common eigenspaces \citep{rmsnorm}. Rotary embeddings constrain query and key rotations through their position dependence \citep{rope}. The pass checks that all recognized uses of a shared tensor agree and rejects unsupported aliases. Appendix~\ref{app:dag} lists the rules.

\paragraph{Counting blocks.}
For a matrix \(W'=Q_o^\top W Q_i\), a unit write at entry \((a,b)\) maps back to
\[
 (Q_o e_a)(Q_i e_b)^\top .
\]
If the two vectors lie in coordinate blocks of sizes \(d_o,d_i\), the entry touches at most \(d_od_i\) original coordinates. For each tensor axis we merge intersecting rotation groups across the sequence of basis changes. Their Cartesian products give blocks of physical entries. We retain each block containing at least one writable address once. This representation avoids a dense matrix on the parameter vector.

\begin{proposition}[Block certificate]\label{prop:tiles}
For a linear pullback, suppose each writable address maps into one of \(q\) blocks of sizes \(d_b\). Let \(d_{(i)}\) sort the block sizes in decreasing order, padded by zeros. Then
\begin{equation}\label{eq:tiles}
\begin{split}
 D_k\le\widehat D_k
 &=\sum_{i=1}^k d_{(i)}\\
 &=\min_{c\ge 0}\left(kc+\sum_{b=1}^q (d_b-c)_+\right).
\end{split}
\end{equation}
Equality \(D_k=\widehat D_k\) holds if the selected nonempty blocks are disjoint and one legal preparation supplies a full-support column in each.
\end{proposition}

At most \(k\) distinct blocks can be touched. Charge \(c\) per block and add all excesses, then take \(c=d_{(k)}\). For a family of preparations, the certificate must hold uniformly, for instance by taking a common partition or bounding the largest sum over all members. Disjoint full-support witnesses establish equality in the count. Attaining the gain bound also requires suitable coefficients.

Given the partitions, hashing \(s\) addresses in tensors of order at most \(a\) and sorting the resulting blocks takes \(O(sa+q\log q)\) expected time. This is the cost of counting for the specified rules. Appendix~\ref{app:lean} describes the formal check of the counting argument.

\section{How sharing affects attention edits}\label{sec:gqa}

In grouped-query attention, several heads read the same values. This forces them to share a rotation. Does that also force their writes to overlap?

Consider GQA with \(N\) query heads of width \(d\), in \(G\) groups of \(r=N/G\) heads sharing value projections \citep{gqa}. Write \(V_j,b_j\) for the value matrix and bias in group \(j\), and \(O_i\) for the output projection block of head \(i\). For orthogonal \(Q_j\), set
\begin{equation}\label{eq:gqa}
\begin{aligned}
 V'_j&=Q_j^\top V_j,\qquad b'_j=Q_j^\top b_j,\\
 O'_i&=O_iQ_j \qquad(i\text{ in group }j).
\end{aligned}
\end{equation}
This groupwise rotation also appears in work on quantization \citep{gaugequant}. It leaves the attention weights unchanged. Each head forms a weighted sum of values, so the rotation passes through that sum and cancels in \(O'_i\). This identity assumes all consumers of the rotated values are accounted for. It requires no change to queries, keys, the residual stream or tied embeddings.

\begin{theorem}[Saturation for writable output rows]\label{thm:gqa}
Allow exactly the family of rotations \eqref{eq:gqa} and restrict both writers to \(t\) fixed output rows, with \(1\le k\le tNd\). Then
\[
 h=d,\qquad D_k=d\min\{k,tN\}.
\]
If \(k\) divides \(D_k\), the worst local ratio is
\[
 \Gamma_k^*=\sqrt{1+(D_k/k-1)/\tau}.
\]
For inactive protection the exact value is \(\sqrt{D_k/k}\) for every \(k\).
\end{theorem}

\begin{figure}[!htb]
\centering
\begin{tikzpicture}[x=1.48cm,y=.178cm,font=\sffamily\footnotesize]
\foreach \y in {0,5,10,15,20,25}{
 \draw[black!20] (1,\y)--(7.3,\y);
 \node[anchor=east] at (.89,\y){\y};
}
\node[anchor=west,black] at (.64,27.45){\textbf{Worst-case gain} \(\times\)};
\draw[black] (1,25)--(1,0)--(7.3,0);
\draw[black!20,dashed,thick] (5,0)--(5,25);
\foreach \x in {1,...,7}{
 \node[below] at (\x,-.14){\x};
}
\node at (4.1,-5){Writable output rows \(t\)};
\draw[black,very thick] (1,3.74166)--(2,5.2915)--(3,6.4807)--(4,7.4833)--(5,8)--(7,8);
\draw[black,thick,dashed] (1,10.24695)--(2,14.73092)--(3,18.13836)--(4,21)--(5,22.4722)--(7,22.4722);
\foreach \x in {1,...,7}{
 \pgfmathsetmacro{\va}{sqrt(min(14*\x,64))}
 \pgfmathsetmacro{\vb}{sqrt(1+8*(min(14*\x,64)-1))}
 \fill[black] (\x,\va) circle (1.9pt);
 \draw[black,fill=white,thick] (\x,\vb) ++(-2.15pt,-2.15pt) rectangle ++(4.3pt,4.3pt);
}
\node[black,anchor=east] at (7.22,19.25){\(\tau=1/8\)};
\node[black,anchor=east] at (7.22,5.3){\(\tau=1\)};
\end{tikzpicture}
\caption{Five writable rows suffice for saturation with 14 query heads and \(d=k=64\). The dashed and solid curves give the largest attainable local gain over targets and guards at two protection levels, allowing overwrites.}
\label{fig:results}
\end{figure}
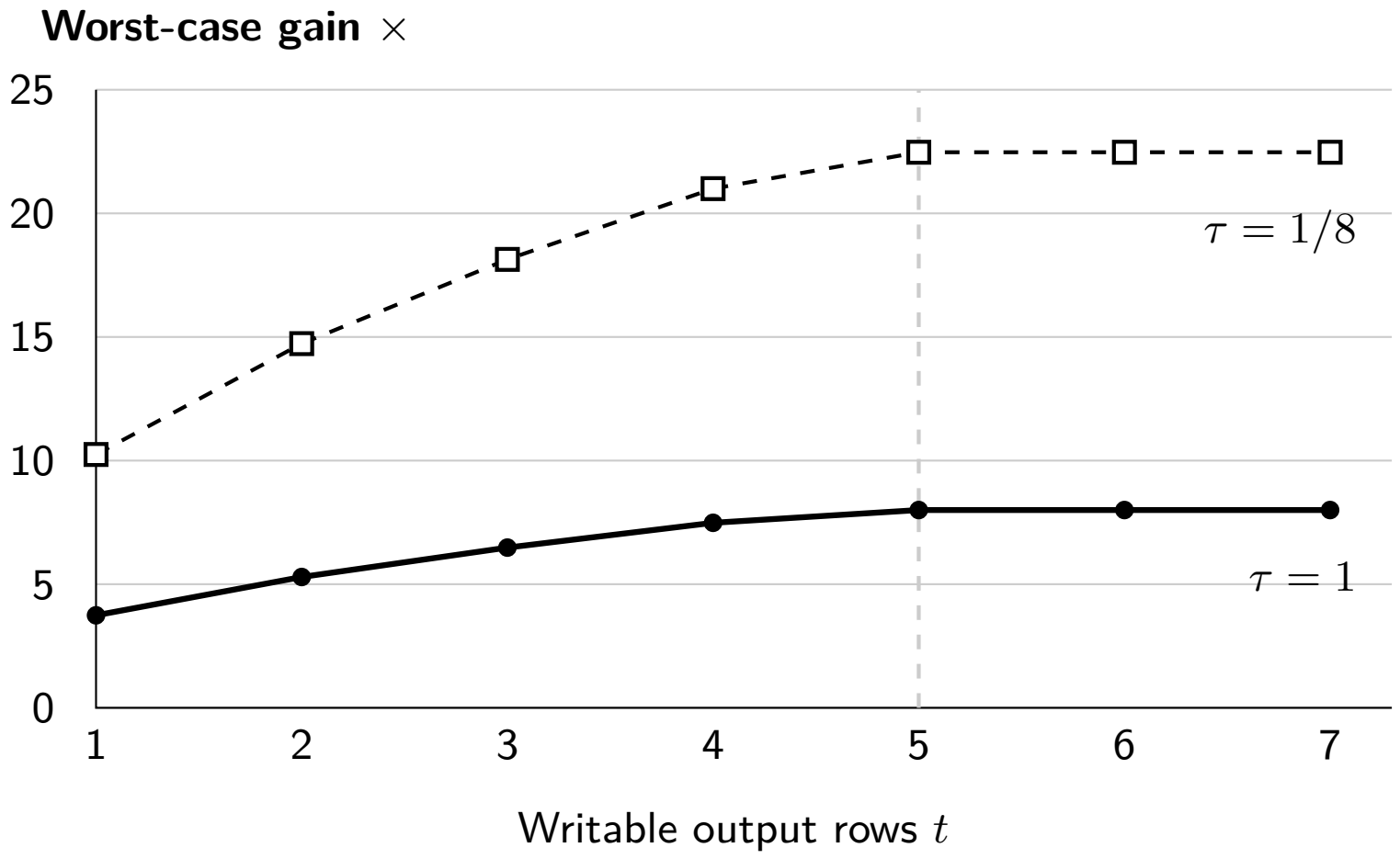

Each row--head pair gives one disjoint block of size \(d\). Use an equal-magnitude first column for each \(Q_j\). The writer can use this same column at \(\min\{k,tN\}\) different pairs, with equal coefficients. The resulting unit vector attains the support and magnitude requirements of Theorem~\ref{thm:gain}. Sharing the rotation leaves the scalar addresses distinct. For \(k=d\), the ratio saturates at \(t=\lceil k/N\rceil\), even when many more rows are available (Figure~\ref{fig:results}).

\subsection{Can the writer use only newly cleared entries?}\label{sec:zero}

The first column in the previous construction need not yield a zero in the prepared matrix. Clearing one entry per head imposes several simultaneous constraints on that column. Stack the \(r\) fragments of one selected output row in group \(j\) as \(A_j\in\mathbb R^{r\times d}\). A shared direction must belong to their common nullspace.

\begin{proposition}[Zero-only writes]\label{prop:zero}
Suppose \(r<d\) and in each group some original column of \(A_j\) is nonzero in every row. Put
\[
 \ell_j=d-\operatorname{rank}A_j,\qquad
 L=\sum_{j=1}^G r\ell_j\ge N(d-r).
\]
For \(N\le k\le L\), one preparation determined by the weights clears at least \(N\) previously nonzero entries. On these addresses the worst local gain against the best \(k\) original entries in the row satisfies
\[
 \Gamma_{k,\mathrm{zero}}^*\ge
 \sqrt{1+(L/k-1)/\tau}.
\]
\end{proposition}

Choose a vertex \(a_j\) of \(\ker A_j\cap[-1,1]^d\). At least \(\ell_j\) coordinates have absolute value one, since otherwise a nonzero kernel direction fixing all saturated coordinates would permit motion in both directions. Put \(a_j/\|a_j\|_2\) in the chosen column of \(Q_j\). Write a value proportional to \(\|a_j\|_2\) in each cleared entry of group \(j\). The normalized pullback \(u\) then has \(\|u\|_\infty^2\le1/L\). No \(k\) original coordinates can capture more than \(k/L\) of its squared energy. Applying \eqref{eq:sharp} proves the result. The direction is available before a task arrives. The lower bound describes a target chosen to use it.

\subsection{How much work can a basis do?}\label{sec:qr}

The construction above uses only the original weights to select a basis. Now give the editor the desired row update before it chooses \(Q_j\), and allow overwrites. The editor can use the rotation to concentrate the entire update into a small number of entries.

\begin{proposition}[Generic write count]\label{prop:qr}
For \(r\le d\), every increment of one output row has an implementation under \eqref{eq:gqa} using at most \(Gr(r+1)/2\) subsequent writes. Almost every such increment requires that many. For \(s\) generic increments under one common preparation, with \(sr\le d\), the minimum total count is \(Gsr(sr+1)/2\).
\end{proposition}

Here \emph{generic} means outside a Lebesgue null set. We count changed entries separately for each request, measured from the same prepared checkpoint, even when indices recur. For one increment, stack the desired fragments as \(D_j\in\mathbb R^{r\times d}\). Complete QR on \(D_j^\top\) gives a rotation making \(D_j Q_j\) triangular with the remaining columns zero. Conversely \(D_jD_j^\top\) is invariant and varies in a cone of dimension \(r(r+1)/2\). A fixed pattern with fewer parameters cannot cover positive measure in that cone. There are finitely many patterns. Stacking the increments proves the shared case (Appendix~\ref{app:gqa}).

For \(G=2,r=7,d=64\), a single dense row update fits in 56 writes. Two generic updates under a common basis require 210 writes in total for exact implementation. At 64 writes per request, the timing of the basis choice changes which requests the editor can realize.

\section{Experiments}\label{sec:experiments}

We follow a write through three tests. First we clear and refill a group of weights inside one attention head. We then ask whether the directions predicted by the graph actually appear at the layer output. Finally, we edit a whole row and measure the effect on next-token predictions. Within each test, both editors use the same physical domain.

\subsection{Does cheaper preparation buy a better write?}\label{sec:paired}
We compare two ways to free 16 entries in a single head. One clears the first 16 coordinates in the original basis. The other clears the 16 lowest-energy directions of an uncentered PCA fit on banking inputs, using a common rotation per KV group. We measure what the refill adds to the prepared model.

For each basis \(Q\), split the protected features into \(XQ=[K\ U]\) and the weights into \(Q^\top\beta=(v,w)\). Clear \(w\) and freeze the least-squares correction on \(K\). A refill \(z\) on the cleared axes \(Q_U\) gives the physical update \(x=Q_Uz\) and costs \(\|Xx-e\|^2\). Both policies use the same physical radius and budget for the change in projection output.

\begin{figure}[!htb]
\centering
\input{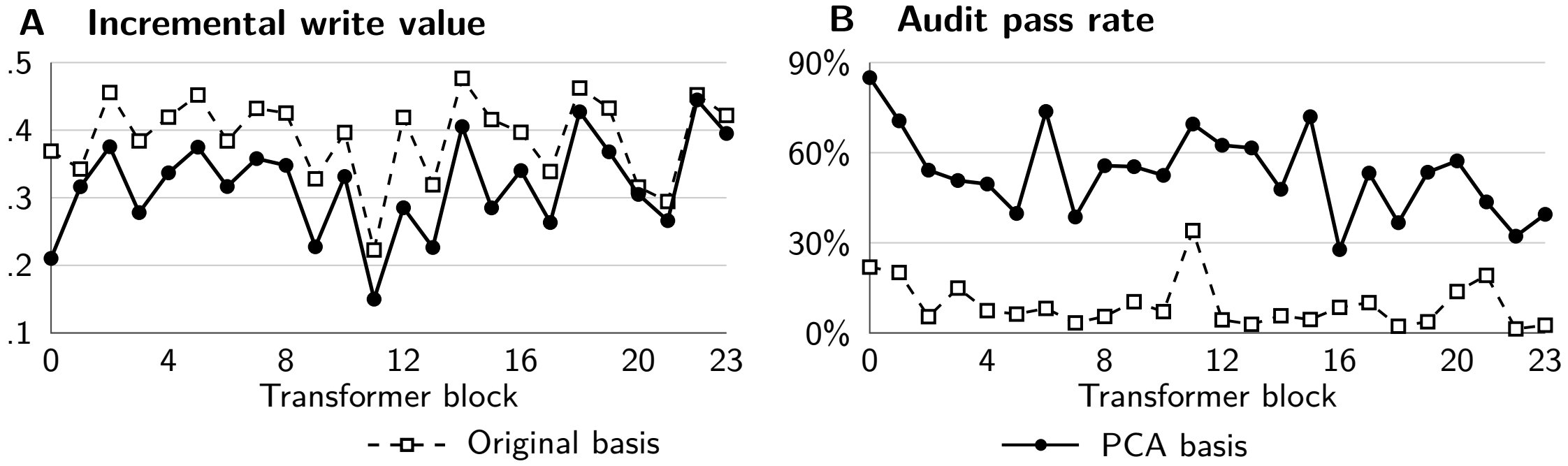}
\begin{tikzpicture}[font=\sffamily\footnotesize]
\begin{scope}[x=.278cm,y=6.4cm]
\node[black,anchor=west,font=\sffamily\bfseries\small] at (-1.6,.56){A\quad Incremental write value};
\foreach \v in {.1,.2,.3,.4,.5}{
 \draw[black!20] (0,\v)--(23,\v);
 \node[anchor=east] at (-.15,\v){\v};}
\foreach \i in {0,4,8,12,16,20,23}\node[below] at (\i,.097){\i};
\draw[black!70] (0,.5)--(0,.1)--(23,.1);
\draw[black,dashed,line width=.75pt] plot[mark=square*,mark options={solid,fill=white},mark size=1.7pt] coordinates {\rawPts};
\draw[black,line width=1pt] plot[mark=*,mark size=1.5pt] coordinates {\pcaPts};
\node[black] at (11.5,.008){Transformer block};
\end{scope}
\begin{scope}[shift={(7.75cm,0)},x=.278cm,y=2.84444cm]
\node[black,anchor=west,font=\sffamily\bfseries\small] at (-1.9,1.26){B\quad Audit pass rate};
\foreach \v/\txt in {0/0,.3/30,.6/60,.9/90}{
 \draw[black!20] (0,\v+.225)--(23,\v+.225);
 \node[anchor=east] at (-.15,\v+.225){\txt\%};}
\foreach \i in {0,4,8,12,16,20,23}\node[below] at (\i,.218){\i};
\draw[black!70] (0,1.125)--(0,.225)--(23,.225);
\begin{scope}[yshift=.64cm]
\draw[black,dashed,line width=.75pt] plot[mark=square*,mark options={solid,fill=white},mark size=1.7pt] coordinates {\rawAud};
\draw[black,line width=1pt] plot[mark=*,mark size=1.5pt] coordinates {\pcaAud};
\end{scope}
\node[black] at (11.5,.018){Transformer block};
\end{scope}
\draw[black,thick,dashed] (3.0,-.42)--(3.73,-.42);
\draw[black,fill=white,thick] (3.37,-.42) ++(-1.5pt,-1.5pt) rectangle ++(3pt,3pt);
\node[anchor=west] at (3.8,-.42){Original basis};
\draw[black,thick] (9,-.42)--(9.73,-.42);
\fill[black] (9.37,-.42) circle (1.6pt);
\node[anchor=west] at (9.8,-.42){PCA basis};
\end{tikzpicture}
\caption{Clearing low-energy PCA directions makes refills less useful on average (left) but more likely to pass an independent layer-output check (right). Each point averages the same paired cases within one block. Both methods use 16 slots and frozen compensation. We normalize improvement by \(R\|g\|\).}
\label{fig:pair}
\end{figure}

We test 16 evenly spaced output rows in each of 24 blocks and all 14 query heads of Qwen2.5-0.5B. At each of the 5,376 sites we optimize a first-order next-token score separately for three target domains (Appendix~\ref{app:paired}).

PCA reduced initial damage at 5,030 sites (93.6\%). Both methods met the initial cap at 4,874 sites. Among these, PCA was cheaper at 4,534 sites, giving 13,602 site--target pairs. In 10,118 of those pairs (74.4\%), the cheaper preparation left a \emph{less} useful write.

Across all jointly feasible sites, PCA reduced the mean normalized gain from 0.387 to 0.315 and raised the audit pass rate from 9.7\% to 53.9\%. Both trends held in every block (Figure~\ref{fig:pair}). A rotated write could reach all 64 weights, yet the selected directions often carried less of the target signal.

\subsection{Is the cost ranking specific to PCA?}\label{sec:mechanism}
Does the ordering persist within a single basis? We test the original, PCA and random orthogonal bases. In each, split the 64 axes into four consecutive blocks of 16. Compare all six pairs, keeping pairs that meet the initial cap in all three bases. This leaves 11,974 comparisons at 4,279 sites. We rank the two blocks by cost separately in each basis and weight comparisons and tasks equally.

For a cleared subspace with projector \(P\), define
\[
 A=\frac{\|Pg\|}{\|g\|},\qquad
 W=\frac{V_{\rm inc}}{R\|g\|},\qquad L=A-W\ge0.
\]
Here \(A\) measures task alignment without the final guard and \(L\) is the value lost to that guard. Both are computed for the same preparation. Thus the difference in guarded values is exactly \(\Delta W=\Delta A-\Delta L\).

\begin{table}[!htb]
\centering
\caption{Cheaper minus more expensive mask within each basis, on the same feasible pairs. Guard relief is \(-\Delta L\). The last column counts how often the cheaper mask yielded less guarded value, in percent.}
\label{tab:mechanism}
\small\setlength{\tabcolsep}{9pt}
\begin{tabular}{@{}lrrrr@{}}
\toprule
Basis & \(\Delta A\) & Guard relief & \(\Delta W\) & Loss (\%) \\
\midrule
Original & $-0.0317$ & $+0.0339$ & $+0.0021$ & 48.7\\
Random & $-0.0029$ & $+0.0113$ & $+0.0084$ & 46.2\\
PCA & $-0.0930$ & $+0.0566$ & $-0.0364$ & 65.1\\
\bottomrule
\end{tabular}
\end{table}

Cheaper masks capture less task signal on average in all three bases (Table~\ref{tab:mechanism}). Only in the PCA comparison does that loss exceed the reduction in guard penalty. Weighting sites equally preserves the signs. Without any feasibility filter, the cheapest and most expensive of four PCA blocks have mean alignments 0.325 and 0.720. For random rotations they are 0.494 and 0.495. This links the large loss to the spectral ordering in this experiment.

\paragraph{Same PCA axes, different masks.}
Keeping every PCA vector fixed, form block \(j\) from eigenvalue ranks \(j,j+4,\ldots,j+60\) for \(j=1,\ldots,4\). This spreads high and low variance directions across masks. On 8,624 index pairs at 3,200 sites feasible in both groupings, cheaper masks lose 0.0364 on average with contiguous ranks but gain 0.0029 with interleaving. Their loss frequencies are 65.2\% and 48.4\%. Thus the negative ordering can disappear without changing any basis vector. It depends on which directions are offered together.

\paragraph{Testing a prescribed update.}
We next allow the basis to depend on the request. At each site we ask whether a refill can realize \(x_*=Rg/\|g\|\), using the same layer guard and \(C=B\). All 16,128 site--task combinations satisfy the initial threshold \eqref{eq:price}. Only 3,769 also meet the final budget with one cleared slot. With up to two slots, 7,957 meet it. By Theorem~\ref{thm:price}, clearing more slots in the same head cannot rescue the remaining requests under this protocol.

The second slot adds 4,188 feasible requests. Among all 7,957 feasible requests, 225 have nonpositive total linear score for every compensator by Corollary~\ref{cor:net} (Appendix~\ref{app:mechanism}).

\subsection{Can the graph predict joint support?}

We trace 22 small inference checkpoints spanning language transformers, vision transformers, residual convolutional networks and diffusion transformers \citep{vis,res,dit}. For each we construct equivalent weights and record the entries cleared by the implemented rules. For each address, the product of its axis factors gives the support of its pullback column. We compare this diagnostic with the symbolic block count. For all 22 checkpoints the numerical support of one column per selected block suffices to match the joint bound. On the tested inputs, direct replay of mapped edits agrees with the prepared networks to within \(6\cdot10^{-14}\) in maximum absolute output error in float64. 

\begin{table}[!htb]
\centering
\caption{Graph bounds at \(k=64\) for implemented zero-only preparations. The last column bounds gain for inactive protection. The seven language models (LMs) differ in the size of groups sharing a final normalization gain. We show both endpoints.}
\label{tab:dag}
\small
\setlength{\tabcolsep}{9pt}
\begin{tabular}{@{}lrrr@{}}
\toprule
Model and rule & \(h\) & \(\widehat D_{64}\) & Bound\\
\midrule
LM, group size 1 & 16 & 1,024 & 4.00\\
LM, group size 64 & 1,024 & 15,360 & 15.49\\
ViT, attention (6) & 12 & 768 & 3.46\\
DiT, attention (3) & 24 & 1,536 & 4.90\\
Residual CNN, BN bias (6) & 1 & 64 & 1.00\\
\bottomrule
\end{tabular}
\end{table}

Table~\ref{tab:dag} shows why repeated coverage matters. With groups of 64, the language model exposes only eight blocks of size 1,024. The remaining blocks have sizes 128 and 64. The largest 64 total \(8\cdot1{,}024+56\cdot128=15{,}360\). Using only \(h\) gives a gain bound of 32, more than twice the joint bound. At the other extreme, clearing batch-normalization offsets by rescaling the preceding convolution and the normalization gain leaves their write directions unchanged. The resulting addresses offer no advantage over writing the original biases.

We also control the activation in a chain of three \(3\times3\) convolutions with widths \(3,4,8,3\), allowing writes to all scalar weights. With \(k=8\), the middle kernel exposes nine spatial blocks of size \(4\cdot8\). Inserting a ReLU after the width-eight layer eliminates the dense rotation there. Our allowed rotations now have \(h=4\). Equal-magnitude constructions attain the predicted inactive-guard ratios of \(\sqrt{32}\) and \(2\) respectively.

\subsection{Can the gain appear at a real layer output?}

We use the final attention layer of Qwen2.5-0.5B base \citep{qwen25}. It has \(N=14\), \(G=2\) and \(d=64\). The one-row bound at \(k=64\) is \(\sqrt{14}\) when protection is inactive and \(\sqrt{105}\) at \(\tau=1/8\). Allowing overwrites, a rotation with an equal-magnitude first column reaches both ratios on the objectives of \eqref{eq:sharp}. Can we approach these values using only newly cleared entries?

On output row 800 (zero-based, selected using the support gradients), both \(7\times64\) matrices \(A_j\) have rank seven. Proposition~\ref{prop:zero} gives \(L=798\). For this instance we seek nearly equal magnitudes by refining sign vectors and projecting them into each kernel. The resulting preparation clears 14 previously nonzero entries, one per head. The projected vectors satisfy \(\max_j\|A_j a_j\|_\infty<6.6\cdot10^{-17}\) before unit normalization. We use these entries to write a unit direction \(u\) with all 896 coordinates nonzero in the original row.

\begin{table}[!htb]
\centering
\caption{Constructed output measurements on Qwen. The guarantee uses Proposition~\ref{prop:zero}. The middle columns use the same 14 writes with different linear readouts. The ceiling allows any 64 entries after rotation.}
\label{tab:probe}
\small
\setlength{\tabcolsep}{9pt}
\begin{tabular}{@{}crrrr@{}}
\toprule
\(\tau\)& Guarantee & \(g=u\) & \(g=f\) & Ceiling\\
\midrule
1 & 3.53111 & 3.69109 & 3.74155 & 3.74166\\
\(1/8\) & 9.63068 & 10.09918 & 10.23723 & 10.24695\\
\bottomrule
\end{tabular}
\end{table}

Can we see this direction in the layer output? We collect the inputs to the output projection at 2,304 positions in 192 banking excerpts. The matrix \(X\in\mathbb R^{2304\times896}\) has smallest singular value \(0.0821\) and condition number about 7,798. The change to the selected scalar output across positions is exactly \(\Delta y=Xx\) in real arithmetic. Thus \(g^\top X^\dagger\Delta y\) measures the target, and applying \eqref{eq:sharp} to \(X^\dagger\Delta y\) measures the cost. These measurements use the same activations that define the readout.

Table~\ref{tab:probe} reports the attained ratios for \(g=u\) and \(g=f=\operatorname{sign}(u)/\sqrt{896}\). Both use the guard built from \(u\). The best direct mask consists of the 64 largest magnitudes of \(u\) in both cases (Appendix~\ref{app:probe}). For the sign target without active protection, direct and prepared scores are \(0.267261\) and \(0.999971\). We chose these readouts to expose the attainable gain. A next-token objective fixes the readout independently of this construction.

\Needspace{5\baselineskip}
\subsection{What changes on next-token tasks?}\label{sec:real}

We keep the same model, row and write budget. We use short excerpts from AG News, Rotten Tomatoes and Emotion for next-token prediction \citep{agnews,rotten,emotion}. Each domain supplies 32 support and 96 held-out contexts, each with 12 input tokens and one observed next token. We selected row 800 for all methods by maximizing the sum of squared row-gradient norms across the three support sets. 

We maximize the linearized mean support log probability with \(R=0.05\) and \(B=2\cdot10^{-5}\). The guard is the conditional model Fisher over the full vocabulary, corresponding locally to a KL cap of \(10^{-5}\) nats. The \emph{bank} guard uses 128 Banking77 inputs \citep{banking77}. The \emph{mixed} guard puts half its mass on these inputs and half on the exact target support contexts.

\paragraph{Three policies.}
The direct editor selects a fresh mask in the original row. Fixed PCA uses a basis computed only from the uncentered second moments of banking activations, pooled over the heads in each group. The basis is shared across tasks, although the row and masks are task-informed. Adaptive QR first solves the dense local problem and then uses Proposition~\ref{prop:qr} to implement it. Both rotated methods allow overwrites. QR may choose new rotations for every target and guard.

\paragraph{Comparing against every mask.}
For \(H=L^\top L\) and any vector \(y\), decompose the objective into \((g-L^\top y)^\top x+y^\top Lx\). Writing \(\|v\|_{[k]}\) for the norm of the \(k\) largest magnitudes gives
\begin{equation}\label{eq:dual}
 V_0\le R\|g-L^\top y\|_{[k]}+\sqrt B\|y\|_2.
\end{equation}
We use numerical minimization to find \(y\). The inequality holds for every candidate, regardless of convergence. A greedy mask search with constrained refits supplies feasible lower bounds. Applying both procedures in each basis and dividing opposite endpoints gives the numerical ranges in Table~\ref{tab:local}. 

\begin{table}[!htb]
\centering
\caption{Local gain relative to the optimal direct 64-entry mask on the selected row. The ranges come from numerical bounds on the optima, rounded outward to three decimals.}
\label{tab:local}
\small
\setlength{\tabcolsep}{9pt}
\begin{tabular}{@{}lrrr@{}}
\toprule
& QR & Fixed PCA & QR\\
Target & Bank & Bank & Mixed\\
\midrule
News &1.304--1.307&0.988--0.993&1.033--1.041\\
Reviews &1.358--1.362&1.031--1.041&1.029--1.041\\
Emotion &1.445--1.452&1.034--1.041&1.007--1.019\\
\bottomrule
\end{tabular}
\end{table}

\paragraph{The protected inputs matter.}
Table~\ref{tab:local} shows a clear separation for adaptive QR under the bank guard. Fixed PCA loses on news and wins by a few percent on the other two requests. Under the mixed guard even the adaptive advantage falls below 5\%.

To see why the exact inputs matter, write the target score gradient as \(g=T^\top c\), with \(T^\top T\) the target-context Fisher. This factorization exists for these row updates because the scalar conditional information is positive at every target context. If the guard assigns mass \(\alpha>0\) to that Fisher, then
\[
 (g^\top x)^2\le\|c\|_2^2\|Tx\|_2^2
 \le B\|c\|_2^2/\alpha .
\]
Both writers face this additional ceiling. At \(\alpha=1/2\) the dense optimum reaches at least \(99.88\%\) of it on all three tasks. As a retrospective control we replace the matched contexts by disjoint blocks of 32 query texts from the same domain. Across nine such blocks the adaptive ratio lower bounds range from 1.28 to 1.44. Domain overlap alone did not produce the same effect. Appendix~\ref{app:fisher} gives the equality criterion.

\subsection{Finite replay and audit failures}\label{sec:replay}

We replay the support-derived increments through the remaining MLP, normalization and full vocabulary. For the bank guard, mean support gains are 14.596 millinats per next token for the direct solver and 19.988 for adaptive QR. On held-out target texts these fall to 0.064 and 1.043. More importantly, mean KL on an independent 128-context banking audit reaches 19.361 and 21.009 micronats, both well above the nominal cap of 10. Near-perfect preservation on the guard inputs is also insufficient. A QR update in the calibration Fisher kernel gives zero calibration KL up to rounding but 8.245 micronats on average on the audit.

\begin{table}[!htb]
\centering
\caption{Post hoc recalibration on the first banking audit. Mean held-out log-probability gain in millinats per next token, KL in micronats, and the number of tasks exceeding 10 micronats on the fresh panel.}
\label{tab:replay}
\small
\setlength{\tabcolsep}{9pt}
\begin{tabular}{@{}lrrrr@{}}
\toprule
Method & Gain & Recal.\ KL & Fresh KL & Over\\
\midrule
Direct & 0.039 & 9.899 & 8.535 & 0/3\\
Fixed PCA & 0.245 & 9.897 & 9.675 & 1/3\\
Adaptive QR & 0.713 & 9.898 & 8.443 & 0/3\\
\bottomrule
\end{tabular}
\end{table}

We used the first audit to shrink each step, froze the updates, then tested 128 fresh banking contexts (Table~\ref{tab:replay}). On the same held-out target examples, QR gained 0.674 millinats per next token over the direct solver (Appendix~\ref{app:experiments}).

\subsection{Does the row-800 result transfer?}\label{sec:rowsweep}
We repeated the 64-write comparison on eight evenly spaced rows \(0,112,\ldots,784\), selected independently of the gradients. We kept the same 32 support and 96 query contexts per domain, banking guard and recalibration rule. We excluded row 800 from the averages. There a fresh search changed two direct masks and gave a mean advantage of 0.673 millinats. Replaying the frozen steps recovered 0.674.

\begin{table}[!htb]
\centering
\caption{Eight additional rows per domain. Local is the median lower bound on the adaptive QR to optimal direct ratio, computed numerically. Replay columns are mean query gains in millinats per next token after recalibration. Wins count paired QR gains above the implemented direct solver.}
\label{tab:rowsweep}
\small\setlength{\tabcolsep}{9pt}
\begin{tabular}{@{}lrrrr@{}}
\toprule
Domain & Local & Direct & QR & Wins\\
\midrule
News & 1.389 & 0.252 & 0.197 & 4/8\\
Reviews & 1.244 & 0.245 & 0.334 & 7/8\\
Emotion & 1.328 & $-0.025$ & $-0.037$ & 4/8\\
\midrule
All & 1.346 & 0.157 & 0.165 & 15/24\\
\bottomrule
\end{tabular}
\end{table}

All 24 comparisons favored adaptive QR in the local model, with numerical ratio lower bounds from 1.163 to 1.540 (Table~\ref{tab:rowsweep}). On held-out text the mean advantage fell from 0.674 at row 800 to 0.0073 millinats across the additional rows.

On the second banking panel, four direct and six QR updates exceeded the cap. Restricting the comparison after replay to the 17 pairs where both passed, QR won eight times and the mean difference was \(-0.0319\) millinats. The local advantage was consistent across rows. Its transfer to new texts varied even in sign.

\clearpage
\section{Related work}\label{sec:related}

\paragraph{Changing coordinates.}
Equivalent networks can have different sharpness in parameter space \citep{dinh}. SliceGPT uses this freedom for compression \citep{slicegpt}, and QuaRot, SpinQuant and GaugeQuant use it for quantization \citep{quaRot,spinquant,gaugequant}. In object detection, Wang studies how to edit an equivalent reparameterization and fold the update back into the original model \citep{wanglift}. We ask how much a basis change can improve on the best original mask when both writers face the same physical constraints.

\paragraph{Sparse fine-tuning.}
Diff pruning learns sparse task-specific differences \citep{sparseft}. Other methods select entries using Fisher information, submatrix structure, gradient sensitivity or activation statistics \citep{fishmask,submatrix,talos,supertune}. With inactive protection, the best direct score at unit radius is the dual of the \(k\)-support norm \citep{sinsq}. 

SparseGrad changes coordinates to concentrate MLP gradients \citep{sparsegrad}. SVFT learns sparse coefficients on outer products of singular vectors \citep{svft}. In our notation, changing one such coefficient corresponds to a physical update along \(u_i v_j^\top\). Our graph analysis asks when the network can absorb a change of basis so that a single stored weight controls such a direction.

\paragraph{Preserving behavior.}
Optimal Brain Surgeon compensates for pruning under a quadratic loss model \citep{obs}. NeuroCRISPR clears channels by absorption and routes new behavior through them \citep{neurocrispr}. The cross term in \eqref{eq:refill} explains how much of the initial error a subsequent write can undo when compensation is frozen.

ROME, MEMIT and AlphaEdit make factual changes through structured interventions \citep{rome,memit,alphaedit}. CrispEdit uses low-curvature directions to limit disruption \citep{crisp}. Our comparison allows both editors to exploit low curvature.

\section{Discussion}\label{sec:discussion}

The cheapest weights to clear can be poor places to write. In one PCA basis, grouping directions by variance gave the cheaper masks a disadvantage. Interleaving exactly the same axes removed it. What mattered was the gradient captured by the mask and how much of that signal survived the protection constraint.

On Qwen, an adaptive rotation could express a dense row update in 56 writes. This explains the local gain. Across eight additional rows, the mean advantage on unseen text was just 0.0073 millinats per token. A basis can represent an update exactly even when the examples used to select it predict its effect poorly.

\paragraph{Scope.}
We count continuous writes after preparation in a specified part of the network. A request-specific basis can itself carry information about the update. The replay study uses shared text panels from one checkpoint and applies updates above BF16 precision. Transfer across models and the effect of rounding remain open.

A useful rotation must expose directions that serve the task even on inputs the editor has never seen.

\clearpage
\bibliographystyle{unsrtnat}
\bibliography{references}
\clearpage
\newgeometry{textwidth=6.38in,textheight=9.04in,top=1in,headheight=15pt,headsep=18pt,footskip=26pt}
\small
\setlength{\parskip}{3pt plus 1pt minus 1pt}
\appendix
\setlength{\abovedisplayskip}{7pt plus 2pt minus 2pt}
\setlength{\belowdisplayskip}{7pt plus 2pt minus 2pt}
\setlength{\abovedisplayshortskip}{2pt plus 2pt}
\setlength{\belowdisplayshortskip}{5pt plus 2pt minus 2pt}
\fancyhead[L]{\small\itshape Supplementary material}
\noindent{\LARGE\bfseries Supplementary material\par}
\smallskip
\noindent{\large Proofs, experimental protocols and formal verification\par}
\medskip
\section{What a released block costs before and after a write}\label{app:schur}
\subsection{Projection, the generalized Schur complement and the budget}
We prove Proposition~\ref{prop:schur}. Work in a finite observation space with Euclidean loss after whitening by the square root of the chosen positive semidefinite weight. Zero-weight observations are invisible to this loss. Let \(K\in\mathbb R^{n\times s}\), \(U\in\mathbb R^{n\times r}\) denote the resulting feature matrices. A free intercept can be added to \(K\). The symbol \(^{\dagger}\) denotes the Moore--Penrose inverse. No full rank assumption is required.

Write \(P_K=KK^\dagger\), the orthogonal projector onto the retained span. For every correction \(c\) of the retained weights,
\[
 \|Kc-Uw\|^2
 =\|K(c-K^\dagger Uw)\|^2+\|(I-P_K)Uw\|^2 .
\]
The terms are orthogonal. Thus \(c_*=K^\dagger Uw\) is one optimum, and every optimum leaves the same missing response \(e=(I-P_K)Uw\). Write \(C=[K\ U]^\top[K\ U]\). The singular value decomposition gives \(K(K^\top K)^\dagger K^\top=P_K\), so
\[
 S= C_{UU}-C_{UK}C_{KK}^\dagger C_{KU}
   = U^\top(I-P_K)U=E^\top E\succeq0 .
\]
This is the generalized Schur complement \citep{albert}. Exact compensation of this particular \(w\) is equivalent to \(Sw=0\). Exact compensation of \emph{every} \(w\) requires \(S=0\), equivalently \(\operatorname{im}U\subseteq\operatorname{im}K\). Either statement refers to the chosen observations. For a matrix of released coefficients \(W\), summing across outputs gives \(\operatorname{tr}(W^\top S W)\). A fixed positive semidefinite output metric \(M\) yields \(\operatorname{tr}(M W^\top S W)\) by applying the scalar result to the columns of \(WM^{1/2}\).

Once \(c_*\) has been frozen, the response change is \(Uz-e\). Since \(U^\top e=Sw\), expansion proves \eqref{eq:refill}. Taking the larger of \(q(z)\) and \(q(-z)\) proves the two-sign assertion. There is an important protocol difference here. Allowing a fresh optimal refit of \(c\) after every \(z\) would instead give
\(\min_c\|Kc-U(w-z)\|^2=(w-z)^\top S(w-z)\).
The difference between the frozen and refitted costs is \(\|P_KUz\|^2\). Such a refit generally changes further physical weights. A fixed preparation cannot claim the cheaper cost without accounting for that dependence on the write.

For a multi-layer model the features may change after an intervention. The calculation is exact for fixed inputs to this layer and the stated observation. It can also be applied to a linearization with the corresponding Jacobian columns. It does not assert that several independently optimized layer residuals add, or that an empirical covariance certifies global preservation. Conditional activations and cross-layer routing would change the response map and require their own analysis.

\paragraph{Composition with an exact rotation.}
For example, start with a design \(X\), coefficient vector \(\beta\), and a legal orthogonal rotation \(Q\). Then \(X\beta=(XQ)(Q^\top\beta)\). Partition \(XQ=[K\ U]\) and split \(Q^\top\beta=(v,w)\) accordingly. Least-squares compensation gives the preceding \(e\). If \(Q_U\) denotes the removed columns of \(Q\), the response of a refill is \(Uz=XQ_U z\). Its incremental physical representative is \(x=Q_U z\), with \(\|x\|=\|z\|\). Its support is bounded by the union of the corresponding columns of \(Q\). Thus the graph certificate and the Schur cost can describe the very same operation. For \(w=0\) the residual is zero, including cases with no redundancy in \(U\). The rotated features must remain fixed through compensation for this argument to apply.

\subsection{Clearing costs for a single request and a shared subspace}\label{app:frontier}
We prove the final-budget test used in Section~\ref{sec:price}. Let \(p\ge3\), \(H\succ0\), \(x\ne0\), and define
\[
 Y=H^{1/2}\beta,\qquad h=H^{-1/2}x,\qquad y=H^{1/2}x,\qquad r=H^{1/2}d.
\]
Write \(r_0=\operatorname{proj}_{h}Y\), \(s=Y-r_0\), \(L=\|s\|^2\), \(c=\|r_0\|^2=c(x)\). Any invertible square factor \(F\) with \(F^\top F=H\) works by replacing \(H^{1/2}\) by \(F\) and \(H^{-1/2}\) by \(F^{-\top}\).

\begin{proposition}[Exact final cost for a given increment]\label{prop:twoslot}
For \(C<c\) the preparation is infeasible. For \(C\ge c\) and \(L>0\), define
\[
 a_0=1-2\frac{y^\top s}{L},\qquad b_0=\|\operatorname{proj}_{\{h,s\}^\perp}y\|,\qquad T=\min\{C-c,L\}.
\]
Over all allowed subspaces of at most two cleared slots, the minimum final squared cost is
\begin{equation}\label{eq:mincost}
 F_C(x)=\|y-r_0\|^2+\min_{0\le t\le T}
 \left[a_0 t-2b_0\sqrt{t(1-t/L)}\right].
\end{equation}
When \(L=0\) only \(t=0\) is possible and \(F_C(x)=\|y-r_0\|^2\).
\end{proposition}
\begin{proof}
By Theorem~\ref{thm:price}, a change \(d\) is attainable precisely if \(\beta-d\) is orthogonal to both \(x\) and \(Hd\). Equivalently
\[
 h^\top(Y-r)=0,\qquad r^\top(Y-r)=0.
\]
The first identity writes \(r=r_0+v\), \(v\perp h\). The second gives \(s^\top v=\|v\|^2=t\), so \(\|r\|^2=c+t\), \(0\le t\le L\). For \(L>0\),
\[
 v=(t/L)s+\sqrt{t(1-t/L)}\,n,\qquad
 \|n\|=1,\quad n\perp h,s.
\]
Such an \(n\) exists for \(p\ge3\). Every vector of this form satisfies both identities, so minimizing over \(t,n\) is exact. Maximize \(y^\top n\) by choosing the projected direction, or any admissible unit vector when the projection is zero. Expanding \(\|y-r\|^2\) gives \eqref{eq:mincost}. At \(L=0\), the second identity forces \(v=0\). The construction recovers the optimal \(d\), hence a basis. For \(p=2\) and \(L>0\) only the endpoints \(0,L\) are possible, subject to the cap.
\end{proof}
For \(L>0\) the objective is convex since the square root of the nonnegative concave quadratic is concave on \([0,L]\). For \(p\ge3\) and \(b_0>0\) the minimizer is
\[
 t_* = \min\left\{T,\frac L2\left(1-\frac{a_0}{\sqrt{a_0^2+4b_0^2/L}}\right)\right\}.
\]
The interior derivative is \(a_0-b_0(1-2t/L)/\sqrt{t(1-t/L)}\). Solving for its zero before truncating to \([0,T]\) gives the displayed value. For \(b_0=0\) choose the endpoint minimizing \(a_0 t\). In dimension two compare only the allowed endpoints, and in dimension one \(L=0\). The joint feasibility test is \(c(x)\le C\) and \(F_C(x)\le B\). This solves the inverse problem for each requested \(x\). Maximizing a general task over all feasible directions can still require search. For \(H=I\), \(y=h\), so \(a_0=1,b_0=0\) when \(L>0\). One slot then always suffices.

\paragraph{Strict need for a second cleared slot.}
Take \(H=\operatorname{diag}(1,4,1)\), \(\beta=e_3\), \(x=(1,1,0)^\top\), \(R=\sqrt2\), \(C=1/4\), \(B=9/2\). Then \(r_0=0\) and the one-slot cost after writing is \(5\). Here \(L=1\), \(a_0=1\), \(b_0=3/\sqrt5\). Choosing \(t=1/4\) yields final cost \(5+1/4-3\sqrt{3}/(2\sqrt5)<9/2\). Spending more on preparation can reduce final damage. The direction and its incremental score stay fixed.

\Needspace{8\baselineskip}
\paragraph{A basis fixed before the request.}
Suppose \(H=I\) and all orthogonal bases are allowed. We choose the same \(k\) cleared axes for every request. Their span has orthogonal projector \(P\). The choice may use the second moment \(\Sigma=\mathbb E[gg^\top]\) of the task gradient, but only the refill may depend on the realized \(g\). Let \(q(P)=\|P\beta\|^2\) be the initial cost. Assume the final guard is inactive for all admissible refills, as holds when \(\sqrt B\ge R+\sqrt C\).

The resulting trace problem has the same rank-one constraint as a mean constraint in fair PCA \citep{olfat}. Here the weight vector takes the place of a group-mean difference, and the budget measures the cost of clearing the subspace. We give the scalar dual explicitly.

\begin{proposition}[Optimal shared subspace]\label{prop:sharedprice}
Let \(1\le k<p\), \(R>0\), \(C\ge0\), and let \(\Sigma\) be finite. Write \(\mathcal P_k\) for the rank-\(k\) orthogonal projectors on \(\mathbb R^p\) and \(\lambda_j^\downarrow\) for the \(j\)-th largest eigenvalue. The maximum expected squared incremental value satisfies
\begin{equation}\label{eq:sharedprice}
 \max_{\substack{P\in\mathcal P_k\\q(P)\le C}}
 \frac{\mathbb E[V_{\rm inc}(P,g)^2]}{R^2}
 =\max_{\substack{P\in\mathcal P_k\\q(P)\le C}}\operatorname{tr}(P\Sigma)
 =\inf_{\lambda\ge0}\left\{\lambda C+
 \sum_{j=1}^k\lambda_j^\downarrow(\Sigma-\lambda\beta\beta^\top)\right\}.
\end{equation}
\end{proposition}
\begin{proof}
For each \(g\), maximizing \(g^\top x\) over \(Px=x\), \(\|x\|\le R\), gives \(V_{\rm inc}(P,g)=R\|Pg\|\). Taking the expectation of its square gives the trace identity. Set \(f(P)=\operatorname{tr}(P\Sigma)\) and
\[
 D(\lambda)=\max_{P\in\mathcal P_k}\{f(P)+\lambda(C-q(P))\}.
\]
Each \(D(\lambda)\) with \(\lambda\ge0\) bounds the constrained maximum from above. In an eigenbasis of \(\Sigma-\lambda\beta\beta^\top\), the diagonal entries of \(P\) lie in \([0,1]\) and sum to \(k\). Placing unit mass on the top \(k\) eigenvalues attains the maximum and gives the expression in braces in \eqref{eq:sharedprice}.

For \(C>0\), a rank-\(k\) subspace in \(\beta^\perp\) gives \(D(\lambda)\ge\lambda C\), so the continuous convex function \(D\) attains its minimum at some \(\lambda_*\ge0\). Among maximizers at \(\lambda_*\), let \(q_{\min},q_{\max}\) be the extreme costs. The right derivative is \(C-q_{\min}\). Indeed, for \(h>0\), a maximizer \(P_h\) at \(\lambda_*+h\) gives
\[
 C-q_{\min}\le \frac{D(\lambda_*+h)-D(\lambda_*)}{h}\le C-q(P_h).
\]
By compactness, every limit point of \(P_h\) as \(h\downarrow0\) maximizes at \(\lambda_*\). The left derivative for \(\lambda_*>0\) is similarly \(C-q_{\max}\).

If \(\lambda_*=0\), then \(q_{\min}\le C\), so a feasible maximizer attains the bound. Otherwise \(q_{\min}\le C\le q_{\max}\). Maximizing subspaces include every eigenspace strictly above the cutoff and fill the remaining dimension in the cutoff eigenspace. When the costs differ, rotating one selected direction there from orthogonal to the projection of \(\beta\) to parallel with it, keeping the other selected directions orthogonal to both, realizes every intermediate cost. A maximizer with \(q(P)=C\) therefore attains \(D(\lambda_*)\).

For \(C=0\), let \(M_0\) be the maximum of \(f\) over subspaces in \(\beta^\perp\). Any maximizer \(P_\lambda\) for \(D(\lambda)\) satisfies
\[
 M_0\le D(\lambda)=f(P_\lambda)-\lambda q(P_\lambda)
 \le f(P_\lambda)\le\operatorname{tr}(\Sigma).
\]
Thus \(q(P_\lambda)\to0\) as \(\lambda\to\infty\). Every limit point is feasible and has value at most \(M_0\), so \(D(\lambda)\to M_0\).
\end{proof}
For example, if \(\Sigma=\alpha I+\delta\beta\beta^\top\succeq0\), then \(\mathbb E[V_{\rm inc}^2]/R^2=k\alpha+\delta q(P)\). The slope can have either sign. The objective here averages the squared value of each refill. Optimizing the mean unsquared value is a different problem.

\paragraph{Why spectral sorting can matter.}
In an eigenbasis of \(H\succ0\), clearing a set \(J\) costs \(\sum_{i\in J}\lambda_i\beta_i^2\). For a fixed gradient \(g\) and inactive final protection, the squared incremental value is \(R^2\sum_{i\in J}g_i^2\). If \(g_i^2\) increases with \(\lambda_i\), selecting the smallest eigenvalues minimizes this value at fixed \(|J|\). Even then the cost also depends on the weights. In the experiment PCA pools heads, so the pooled basis need not diagonalize a particular head. This calculation motivates the alignment control without assuming that Qwen follows the spectral model.

\subsection{Theorem~\ref{thm:gain} for a shifted guard and scaled radius}\label{app:shift}
\begin{proof}
Fix a preparation \(a\). Since \(Ax\in L\), the guard is the sum of
\(\|Ax-e_L\|^2\) and \(b_\perp\). The second term is unavoidable. For a feasible write the triangle inequality gives \(\|Ax\|\le\sqrt{B-b_\perp}+\|e_L\|\). This bound concerns a containing ball and does not assert that the maximizing response belongs to a legal support. One may project separately for each allowed mask to obtain a potentially smaller bound, provided the supremum over masks is taken afterwards. If feasibility is required for both \(x\) and \(-x\), averaging the two costs gives \(\|Ax\|^2\le B-q_0\), with \(q_0=\|e_a\|^2\). No such pair exists for \(q_0>B\).

Normalize \(x\) by \(R\), \(A\) by \(\sqrt{\Lambda}\), and the residual by \(R\sqrt{\Lambda}\). Both incremental scores scale equally. In these units \(\|x\|^2\le\kappa^2\) and \(x^\top Hx\le\eta\), whereas the direct steps have unit radius and cost at most \(\tau\). For \(x\ne0\), partition its support into \(n\le m_k\) pieces of at most \(k\) coordinates each. Write \(x=\sum_i a_i u_i\) with unit vectors \(u_i\) on these disjoint pieces and \(a_i>0\). Set
\[
 d_i=u_i^\top(I-H)u_i,\qquad b_i=\min(d_i,1-\tau),\qquad c_i=a_i\sqrt{(1-b_i)/\tau}.
\]
The normalized pieces satisfy
\[
 \|a_i u_i/c_i\|^2=\frac{\tau}{1-b_i}\le1,\qquad
 (a_i u_i/c_i)^\top H(a_i u_i/c_i)
 =\frac{\tau(1-d_i)}{1-b_i}\le\tau .
\]
Each of these direct steps is supported on at most \(k\) scalars. Set \(r_x=\|x\|\). Let \(U_*\) have columns \(u_i\). Its columns are orthonormal. The positive semidefinite matrix \(U_*^\top(I-H)U_*\) has trace \(\sum_i d_i\) at least \(1-x^\top Hx/r_x^2\). If no entry is clipped, \(r_x^2\sum_i b_i\ge r_x^2-\eta\). Otherwise at least one term equals \(1-\tau\), with all others nonnegative. Therefore
\[
 \left(\sum_i c_i\right)^2
 \le \frac{r_x^2}{\tau}\left(n-\sum_i b_i\right)
 \le \frac{(n-1)r_x^2+\max\{\tau r_x^2,\eta\}}{\tau}
 \le \frac{(m_k-1)\kappa^2+\max\{\tau\kappa^2,\eta\}}{\tau}.
\]
The first step is Cauchy--Schwarz. The direct value bounds each normalized piece's score, so \(g^\top x\le V_0\sum_i c_i\). Adding \(t_a\) and taking the supremum gives \eqref{eq:shiftgain}. The proof only requires the two common responses and bounds on support and physical radius. It places no linearity assumption on \(\phi_a\).
\end{proof}

\paragraph{Sharpness with a nonzero residual.}
Consider the common response model itself, in units \(R=\Lambda=1\). Take \(B=\tau\in(0,1)\), \(\kappa=1\), and any \(\eta\in(\tau,1]\). Let \(u\) be a unit vector flat on \(mk\) entries for a positive integer \(m\), and let a fixed writer realize \(u\) with \(k\) writes with joint coverage \(mk\). Take \(g=u\), \(A^\top A=I-(1-\eta)uu^\top\), and \(L\) equal to the full response space. Choose the missing response
\[
 e=(\sqrt{\eta}-\sqrt{\tau})\,Au/\sqrt{\eta}.
\]
Then \(b_\perp=0\), \(B_{\rm eff}=\eta\), and \(x=u\) costs precisely \(\tau\) after preparation. The incremental score is one. Every direct score \(y\) requires squared norm at least \(my^2\) and cost at least \((m-1+\eta)y^2\). A scaled restriction to \(k\) entries of \(u\) reaches \(y=\sqrt{\tau/(m-1+\eta)}\), since \(m\tau\le m-1+\eta\). This attains the coefficient of \eqref{eq:shiftgain}. If a separate initial cost cap \(q_0\le B\) is imposed, the construction still works for \(\eta\le4\tau\). The example is for an affine response model. It makes no claim that every least-squares compensator can realize this alignment.

\paragraph{Why the summaries do not determine the value.}
Take \(p=k=1\), \(A=g=1\), \(R=2\), \(B=1\), and \(x=z\). The two preparations \(e=1/2\) and \(e=-1/2\) have identical cost, support, effective budget, radius, and incremental target. Their attainable incremental maxima are \(3/2\) and \(1/2\) respectively. The missing sign survives in the exact constraint. The theorem provides a uniform comparison, while optimizing a given task requires direction information.

When \(e=0\) and \(\kappa=1\), the coefficient reduces to the original gain bound. In the simple frozen-compensation example without a further change of basis, a refill on \(k\) entries is still an ordinary \(k\)-sparse increment. If the target and protection observations are exactly preserved and their write responses agree, it gives no advantage over all original \(k\)-entry choices. It may still supply useful \emph{zero-initialized} addresses. Conversely a lossless basis change can alter the available directions even when it clears no entries. Neither the initial residual nor the number of zeros suffices to predict the value of the subsequent write.

\subsection{An absorption check on fixed Qwen activations}
\label{app:schur-data}
We use the same last-layer row and short banking windows as the likelihood study. For each of the 14 heads separately, hold all other heads fixed. Let \(U\) be the first 16 pre-projection channels of the head and \(K\) the remaining 48. Divide the features by the square root of the panel size. The coefficients \(w\) are the corresponding 16 original weights. Fit on prefixes of length \(n\) of the 128 calibration examples and evaluate on the same separate 128 banking audit contexts for all three choices. We use no intercept. Each problem has one scalar observation per context. We report the sum of squared discrepancies over the 14 separate trials divided by the corresponding sum with \(c=0,z=0\) on the same panel. We do not combine all head changes in one forward pass.

\begin{center}
\begin{tabular}{@{}rrrrrr@{}}
\toprule
Calibration \(n\)&Rank of \(K\)&Fit, \(z=0\)&Audit, \(z=0\)&Fit, \(z=w/2\)&Fit, \(z=-w/2\)\\
\midrule
32  &32& \(<10^{-25}\)&1.5375&0.2500&0.2500\\
64  &48&0.0506&1.6778&0.2500&0.3512\\
128 &48&0.1993&0.9433&0.2500&0.6486\\
\bottomrule
\end{tabular}
\end{center}
The last two columns use the same frozen compensation. Because \(\langle Uw,e\rangle=\|e\|^2\), the unnormalized difference is exactly \(2q_0\). The 32-row retained design spans the whole calibration space in every head. This explains the zero empirical residual without assuming a global redundancy. At 128 contexts the residual is positive, yet the audit discrepancy is smaller than at 32. This test isolates one projection on fixed features. It leaves the rest of the NeuroCRISPR system unevaluated. The error here is a squared layer-output discrepancy, distinct from the token-level KL used elsewhere.

\section{Comparison domain and equivalent edits}
\label{app:setup}

From here through the gain bound we assume exact preparation, so the zero write is feasible. All norms on parameter vectors are Euclidean unless a subscript says otherwise.
We count a tied scalar once, even if several nodes read it. Fix $p$ original
scalars and $1\leq k\leq p$. Write
\[
 K=\{x\in\mathbb R^p:\|x\|_2\leq R,\ x^\top Hx\leq B\},
 \qquad
 A_0=\{x\in K:\|x\|_0\leq k\}.
\]
The direct comparator may choose any support in this domain after seeing the
objective. For example, in a comparison on one row it may choose any $k$
entries of that row. The comparator changes if the domain changes.

\paragraph{What a pullback must preserve.}
Let $a$ denote a preparation, $\theta_a$ the prepared checkpoint, and $z$ an
increment on its writable scalars. In the exact setting, suppose the observations
$\Phi$ used by the objective and guard satisfy
\begin{equation}
 \Phi(\theta_a)=\Phi(\theta),\qquad
 \Phi(\theta_a+z)=\Phi(\theta+\phi_a(z)),\qquad \phi_a(0)=0.
 \label{eq:app-pull}
\end{equation}
Here the original increment is embedded into the full model by setting all
other entries to zero. For a local model it suffices that the linear score
and quadratic cost of the prepared edit equal $g^\top \phi_a(z)$ and
$\phi_a(z)^\top H \phi_a(z)$. For instance, if $\phi_a(z)=P z$ and the observable
Jacobians satisfy $J_a=J P$, a linear readout of the change and a
positive semidefinite quadratic form on that change have this property.
Equivalence of the two checkpoints at $z=0$ alone gives no such guarantee.

Let $A_1$ be the collection of pullbacks of legal writes with
$\|z\|_0\leq k$, enforcing $\phi_a(z)\in K$. We require the same radius in
original coordinates. A rectangular matrix with orthonormal columns gives
$\|P z\|_2=\|z\|_2$. For a general matrix neither a common radius on the
two coordinate vectors nor a common numerical guard matrix ensures a fair
comparison. We use the pulled-back cost $z^\top P^\top H P z$.
Where the preparation is fixed, take just one $a$. Where it may depend on
the edit, take the union over the declared family. The latter can encode
task information in the frozen tensors.

Define $V_i(g)=\sup_{x\in A_i}g^\top x$, with the zero edit always available.
For $B,R>0$, $g\ne0$, and a bounded $H\succeq0$, some sufficiently short
signed coordinate step gives $V_0>0$. Including the identity with all
direct writes makes $A_0\subseteq A_1$. A rule allowing only prepared
zeros may violate this inclusion, so its ratio can be below one.

\paragraph{An exact comparison independent of coordinates.}
For bounded sets $A_0,A_1$ containing zero and $c\geq0$,
\begin{equation}
 V_1(g)\leq c V_0(g)\text{ for every }g
 \quad\Longleftrightarrow\quad
 \overline{\operatorname{conv}} A_1\subseteq
 c\,\overline{\operatorname{conv}} A_0 .
 \label{eq:app-hulls}
\end{equation}
Indeed, closed convexification preserves every linear supremum. If a point
$y$ of the left hull lies outside the scaled right hull, its nearest point
$q$ in the latter satisfies $(y-q)^\top(v-q)\leq0$ for all $v$ there.
The readout $g=y-q$ then violates the inequality. This proves necessity,
and inclusion proves sufficiency. If admissible readouts span a prescribed
linear subspace and every vector in that subspace is allowed, first project
both sets onto it. Convexification in this argument does not require a
mechanism to deploy mixtures of edits.

\section{The gain inequality, sharpness and its limits}
\label{app:gain}

\subsection{From support size to gain}
Write $P$ for the linear pullback associated with $a$. Define the exact joint coverage
\[
 D_k=\max_{P,\,|S|\leq k}
 \left|\bigcup_{j\in S}\operatorname{supp}(P e_j)\right|,
\]
where $S$ ranges over legal supports for a \emph{single} preparation.
For any realized write the support of its pullback lies in this union.
For the upper bound we need only a number $\widehat D_k$ bounding
$|\operatorname{supp}x|$ for every $x\in A_1$. This formulation also works
when a simulation in original coordinates is nonlinear. Set
\[
 m_k=\max\{1,\lceil\widehat D_k/k\rceil\},\qquad
 \tau=\min\{1,B/(\Lambda R^2)\},\qquad 0\preceq H\preceq\Lambda I
\]
with $\Lambda,R,B>0$. The proofs allow $\widehat D_k=D_k$.

\begin{proof}[Proof of the guarded gain bound]
Replace $x$ by $x/R$, $H$ by $H/\Lambda$, and the budget by $\tau$.
When $B\geq\Lambda R^2$, the normalized guard is redundant. Scores of both
schemes scale by the same factor. In these units take a nonzero prepared
edit $x$ and partition its support into $n=\lceil\|x\|_0/k\rceil\leq m_k$
pieces of size at most $k$. Write $x=\sum_{i=1}^{n} a_i u_i$ where
$a_i>0$ and the $u_i$ are unit vectors on the disjoint pieces. Put
$\rho=\|x\|_2$ and define
\[
 d_i=u_i^\top(I-H)u_i,\qquad
 b_i=\min\{d_i,1-\tau\},\qquad
 c_i=a_i\sqrt{(1-b_i)/\tau}.
\]
Because $1-b_i\geq\tau$ and $1-b_i\geq 1-d_i$, each vector
$a_i u_i/c_i$ has norm at most one and cost at most $\tau$. Thus
$g^\top x\leq V_0\sum_i c_i$. To control this sum, let $U$ have columns
$u_i$. The matrix $U^\top(I-H)U$ is positive semidefinite. Its trace
dominates the Rayleigh quotient in direction $(a_i)_i/\rho$, yielding
\[
 \sum_i d_i\ \geq\ 1-x^\top Hx/\rho^2\ \geq\ 1-\tau/\rho^2.
\]
The same lower bound holds for $\sum_i b_i$. If any term was clipped,
that term alone equals $1-\tau\geq 1-\tau/\rho^2$, and all terms are
nonnegative. Cauchy--Schwarz now gives
\[
 \left(\sum_i c_i\right)^2
 \leq\frac{\rho^2}{\tau}\left(n-\sum_i b_i\right)
 \leq 1+\frac{(n-1)\rho^2}{\tau}
 \leq 1+\frac{m_k-1}{\tau}.
\]
Taking the supremum proves the claim, including $x=0$ by inspection.
\end{proof}

\begin{proof}[Proof for an inactive guard]
Write $\|v\|_{[k]}$ for the Euclidean norm of the $k$ largest entries
in absolute value, padding with zeros as needed. Then $V_0=R\|g\|_{[k]}$.
For any $S$ of size $s>0$, the largest $\min(k,s)$ squared entries on $S$
have average at least the average over $S$. Hence
$\|g_S\|_2\leq\sqrt{\max(1,s/k)}\,\|g\|_{[k]}$.
Apply this to $S=\operatorname{supp}x$ and use
$g^\top x\leq R\|g_S\|_2$.
\end{proof}

\subsection{Sharpness and the no-gain condition}
\label{app:sharp}
In normalized units let a feasible write before imposing the guard produce
a unit vector $u$. Set
\[
 g=u,\qquad H=I-(1-\tau)uu^\top,\qquad p_k=\|u\|_{[k]}^2 .
\]
Then $V_1=1$, since $u$ costs exactly $\tau$ and no unit-ball point has
larger score. For every direct $x$, $y=u^\top x$ satisfies
$y^2\leq p_k\|x\|_2^2$, so
$x^\top Hx\geq (p_k^{-1}-1+\tau)y^2$. Equality holds at
\[
 x=\sqrt{\frac{\tau}{1-(1-\tau)p_k}}\,
     \frac{u_S}{\sqrt{p_k}},
\]
where $u_S$ is zero outside a top-$k$ set. Its norm is at most one. Thus
\begin{equation}
 \frac{V_1}{V_0}=\sqrt{1+\frac{p_k^{-1}-1}{\tau}}.
 \label{eq:app-concentration}
\end{equation}
If $u$ is flat in magnitude on $D\geq k$ entries, $p_k=k/D$. If also
$D=\widehat D_k$ and $k\mid D$, this attains the guarded upper bound.
At $\tau=1$ divisibility is unnecessary. The original units are recovered
by multiplying the witness by $R$ and its guard by $\Lambda$.
This construction chooses an objective and guard after finding the direction.
It establishes a supremum over admissible pairs $(g,H)$.

\begin{proof}[Proof of the no-gain condition]
Suppose the family consists of orthogonal coordinate changes with all masks
available, including the identity, and $K$ is strictly convex with $B>0$.
Then $D_k\geq k$. If $D_k=k$ all prepared increments already lie in $A_0$.
Conversely, if $D_k>k$, choose a witnessing preparation and support. For
each coordinate in the union, the coefficient vectors that cancel that
coordinate form a proper hyperplane. A finite union of these cannot cover
the whole coefficient space. A generic combination therefore has more than
$k$ nonzeros. Scale it to the boundary of $K$, possible by continuity and
orthogonality. At that point a supporting hyperplane of $K$ has a unique
point of contact by strict convexity. Its normal gives a linear objective
whose maximum over the compact direct set is strictly smaller. Strict
convexity holds, for instance, for an inactive guard or $H\succ0$.
\end{proof}

\paragraph{Why a rank-one discount is useful.}
Fix the allowed writes independently of $H$. For a prepared witness $x$ let
$E=I-H$, and $v=Ex/\sqrt{x^\top Ex}$ if the denominator is positive,
$v=0$ otherwise. Cauchy--Schwarz for the form $E$ gives $vv^\top\preceq E$.
Hence $H'=I-vv^\top$ obeys $H\preceq H'\preceq I$ and
$x^\top H'x=x^\top Hx$. The direct optimum cannot increase, while the
selected witness remains feasible. Thus even a search using witnesses
arbitrarily close to the supremum can restrict attention to such guards.

\subsection{A refinement when the coverage is not a multiple of the budget}
\label{app:fractional}
There is an important limitation to simply replacing $m_k$ by $D_k/k$ in
the protected case. With full rotations in three dimensions, $k=2$,
$\tau=1/2$, set
\[
 u=(4,4,-1)^\top/\sqrt{33},\quad
 v=(1,1,8)^\top/\sqrt{66},\quad H=I-uu^\top,\quad
 g=(1,1,8/5)^\top .
\]
The first pair achieves its radius upper bound $\sqrt2$ at cost $1/33$ by the normalized all-ones vector on that
pair. On either mixed pair $S$, dropping the radius gives the upper bound
$\sqrt{\tau g_S^\top H_{SS}^{-1}g_S}
=\sqrt{(1+64/25+(4-8/5)^2/16)/2}=1.4$.
The orthogonal unit vectors $u,v$ make $(u+v)/\sqrt2$ feasible for the
prepared scheme, with a score ratio of $(6.4/\sqrt{33}+14.8/\sqrt{66})/2>1.4679$. Substituting $3/2$
without rounding would have given only $\sqrt2$.

\begin{proposition}[A fractional upper bound]
Let $k\leq D\leq p$ be integers with $D$ bounding every prepared support,
$a=k/D$, $s_0=(1-\tau)/(1+\tau)$, and define
\[
 F(s)=
 \begin{cases}
 \sqrt{1-s^2}, & 0\leq s\leq s_0,\\
 (1-ss_0)/\sqrt{1-s_0^2},&s_0<s\leq 1 .
 \end{cases}
\]
Taking the smaller of the next bound and the integer bound is valid.
\begin{equation}
 V_1\leq
 \frac{F(\sqrt{a(1-\tau)})}{\sqrt{a\tau}}\,V_0
 \leq \frac54\sqrt{1+\frac{D/k-1}{\tau}}\,V_0 .
 \label{eq:app-frac}
\end{equation}
The first factor equals the flat-witness ratio when $\tau=1$ or
$a\leq(1-\tau)/(1+\tau)^2$.
\end{proposition}
\begin{proof}
Work in normalized coordinates. Start with a feasible $x$ of norm one.
Pad its support to $D$ entries and restrict to a uniform $k$-subset, calling
the zero-padded restriction $z$. Then $\mathbb E z=ax$ and
$b=\mathbb E\|z\|_2\leq\sqrt{\mathbb E\|z\|_2^2}=\sqrt a$.
Write $s=\|(I-H)^{1/2}z\|_2/\|z\|_2$ for $z\ne0$, setting $s=0$
otherwise. For $z\ne0$ dividing $z$ by
$\|z\|_2\max\{\sqrt{1-s^2},\sqrt\tau\}/\sqrt\tau$ gives a feasible
direct write. The maximum in this expression is bounded above by the
nonincreasing concave function $F$, since the second branch is the tangent
at $s_0$ and $F(1)=\sqrt\tau$. Weighting the distribution by
$\|z\|_2/b$ gives a mean of $s$ at least
$a\|(I-H)^{1/2}x\|_2/b\geq\sqrt{a(1-\tau)}$ by the triangle inequality.
Jensen's inequality then yields
$a g^\top x\leq b F(\sqrt{a(1-\tau)})V_0/\sqrt\tau$.

For $0<\rho=\|x\|_2<1$ repeat the argument on $x/\rho$ with
$\tau'=\min(1,\tau/\rho^2)$, then scale the direct edits by $\rho$. Indeed $\rho^2\tau'\le\tau$, so the direct optimum at $\tau'$ times $\rho$ is at most the direct optimum at $\tau$.
The first factor of \eqref{eq:app-frac} decreases weakly with $\tau$.
On the circular branch this follows by substitution. On the tangent branch
the factor is $[1+\tau-\sqrt a(1-\tau)^{3/2}]/(2\tau\sqrt a)$,
whose derivative has the sign of $\sqrt{a(1-\tau)}(1+\tau/2)-1\leq0$.
Finally $F(s)/\sqrt{1-s^2}$ increases weakly up to $s=\sqrt{1-\tau}$.
At that endpoint it equals $[1+\tau-(1-\tau)^{3/2}]/(2\tau)\le 5/4$, using
$(1-\tau)^{3/2}\geq1-3\tau/2$. This gives the second inequality.
\end{proof}

\section{A certificate from a typed computational graph}
\label{app:dag}

\subsection{Local identities and composition}
Use column vectors for features. Associate an invertible coordinate map
$C_e$ to each edge $e$, with identity on external inputs and measured
outputs. For a node $v$ with ordered incoming edges $i$ and outgoing
edge $o$, require
\[
 F'_v((C_i a_i)_i)=C_o F_v((a_i)_i)
\]
on all allowed inputs, using the same transformed parameter wherever a
tensor is shared. This equation must hold after inserting the proposed
write on the left and its pullback on the right. Induction along a
topological order gives equality of the measured outputs. Multiple outputs
can be treated as a tuple. In particular all consumers of an edge must
agree on its map. An identity checked on one path alone cannot justify
changing that edge. These are sufficient conditions for
\eqref{eq:app-pull}. The following identities explain the rules used in
the experiments.

\paragraph{Affine maps, convolutions and sums.}
For $a\mapsto Wa+b$, choose $C_i=Q_i^\top$, $C_o=Q_o^\top$ with
orthogonal $Q_i,Q_o$. The transformed parameters are
$Q_o^\top WQ_i,Q_o^\top b$. A write $Z$ into the transformed matrix
corresponds to $Q_o Z Q_i^\top$ in the original, preserving Frobenius
norm. For a convolution apply the identity separately at each spatial
offset and sum. In grouped convolution one must respect the allowed
channel connections. On an isolated pair of convolutions with $c$
intermediate channels and group counts $g_1,g_2$, the implementation
repeats the same rotation on contiguous blocks of width
$\gcd(c/g_1,c/g_2)$. Each block lies within both partitions. Repetition
allows a single transformation of the second kernel's local input axis.
This conservative rule suffices even if larger independent blocks could be
used. Addition and subtraction commute with a common linear map on both
inputs. General orthogonal mixing need not commute with ReLU, as the
map $a\mapsto-a$ already shows. The implementation can therefore leave a
boundary fixed even if a more restricted symmetry survives.

\paragraph{Tied readout and normalization.}
For an embedding table $E$ with one token per row, replacing $E$ by $EQ$
gives features $Q^\top E^\top e_j$ and readout $EQ Q^\top a=Ea$ when
the readout input is transformed compatibly. A write $Z$ in the table
pulls back to $ZQ^\top$ at both uses. Let
$n(a)=a/\sqrt{\|a\|_2^2/d+\epsilon}$ denote the scalar-normalized part of
RMS normalization. Then $n(Q^\top a)=Q^\top n(a)$. A diagonal gain $D$
commutes with $Q$ precisely when $(D_{ii}-D_{jj})Q_{ij}=0$ for every
$i,j$. Multiple such gains impose the intersection of their equal-gain
partitions. This explains how weights can change an inferred bound
without changing the underlying graph.

A separate rule is possible if all consumers of $D n(a)$ are eligible
untied affine maps and $D$ is invertible. With the input rotated, set
$W'=W DQ(D')^{-1}$ and use gain $D'$ for any invertible diagonal $D'$.
Then $W'D'n(Q^\top a)=WDn(a)$. A matrix write $Z$ pulls back to
$ZD'Q^\top D^{-1}$. This map need not preserve norm. For writes confined
to column one, choosing $D'_{11}=1/\|D^{-1}Qe_1\|_2$ makes it isometric
on that column. Additional orthogonal output rotations preserve this
property. Unrestricted writes through this fold require a separate
radius check.

\paragraph{Frozen batch normalization.}
Consider a bias-free convolution producing one channel $a$ followed by
$\gamma(a-\mu)/s+\beta$ with fixed statistics and $s>0$. Put
$b=\gamma\mu/s$ and $q=b/(b-\beta)$ when finite and nonzero. Scaling the
convolution channel by $q$, setting $\gamma'=\gamma/q$ and $\beta'=0$
gives $\gamma a/s-b/q=\gamma(a-\mu)/s+\beta$. Writing into the new offset
corresponds to exactly the same offset increment in the original model.
This creates a zero with unit support. The rule requires an isolated edge
and fixed statistics.

\paragraph{Attention scores.}
A simultaneous orthogonal rotation of each query and its key preserves
their inner product. With positional rotations $R_i$ the score contains
$q_i^\top R_i^\top R_j k_j$. A shared basis commuting with every $R_i$
suffices to preserve it. For the half-split rotary convention, independent
planar rotations in each paired plane have this property. We use no claim
of completeness about the commutant. The value and output identity is
proved in Appendix~\ref{app:gqa} and does not require rotating the queries.

\subsection{Counting distinct parameter blocks}
\label{app:tiles}
On a tensor axis, connect the indices of each declared mixing block of
each inverse transformation. Products of those transformations preserve
the connected components because every factor is block diagonal with
respect to this common coarsening. For an entry with multi-index
$(i_1,\ldots,i_a)$, its pulled-back support lies inside the Cartesian
product of the components containing these indices. One can see this
by applying each inverse step in reverse preparation order. For instance
$e_i e_j^\top$ in a transformed affine map pulls back to
$(Q_o e_i)(Q_i e_j)^\top$. The component sizes therefore multiply.
The procedure counts distinct entries of each physical parameter tensor
and merges repeated uses of the same tensor.

\begin{proof}[Proof of the threshold certificate]
Suppose each address $j$ maps to a block $b(j)$ containing its entire
support. Let $\mathcal B$ consist of the distinct active blocks, with
sizes $d_b$. For any support $S$ of size at most $k$, the set
$J=\{b(j):j\in S\}$ has at most $k$ elements. For every $c\geq0$,
\[
 \left|\bigcup_{j\in S}\operatorname{supp}(P e_j)\right|
 \leq\sum_{b\in J}d_b
 \leq k c+\sum_{b\in\mathcal B}(d_b-c)_+ .
\]
Order the sizes as $d_{(1)}\geq d_{(2)}\geq\cdots$, padding by zeros.
The right side is at least $\sum_{i=1}^k d_{(i)}$ for every $c$, and
$c=d_{(k)}$ gives equality even with ties. This proves the minimum
formula. The inequality permits overlapping blocks. Attaining the sum
is guaranteed when the largest blocks are disjoint and a single
preparation offers a full-support column in each. Full support need
not imply equal magnitudes.
\end{proof}

For a family of preparations use a common valid block envelope or
maximize the certificate over the family. A certificate for one
particular plan only bounds that plan. After computing component labels,
$s$ addresses on tensors of order at most $a$ require $O(sa)$ label
lookups and expected linear-time hashing in the total key length. Sorting
$q$ block volumes costs $O(q\log q)$. These counts exclude graph tracing,
the construction of rotations, and numerical validation. Empty slot sets
represent an empty interface for this rule. They provide no impossibility
result for alternative rules.

\section{Grouped-query attention}
\label{app:gqa}
Let $N=Gr$ query heads have width $d$. Group $j$ shares a value weight
$V_j$ and bias $b_j$. If head $i$ belongs to this group, write
$v_i=\sum_s p_{is}(V_j a_s+b_j)$ for its weighted values at a fixed query.
Its contribution to the output is $O_i v_i$. For $Q_j^\top Q_j=I$ set
\[
 V'_j=Q_j^\top V_j,\qquad b'_j=Q_j^\top b_j,\qquad O'_i=O_i Q_j.
\]
The attention weights $p_{is}$ do not depend on this change. Therefore
$v'_i=Q_j^\top v_i$ and
$(O'_i+Z_i)v'_i=(O_i+Z_i Q_j^\top)v_i$ for every input. This is an
exact identity before any subsequent network operations. All consumers
of the shared values must be accounted for.

\subsection{Exact coverage and gain}
\begin{proof}[Proof for the unrestricted output-row interface]
Allow writes anywhere in $t$ specified output rows. Each scalar pulls
back within one head segment of one row. There are $tN$ disjoint
segments of length $d$, so $D_k\leq d\min(k,tN)$. Choose the first
column of every $Q_j$ to be $\mathbf 1/\sqrt d$ and complete it
orthogonally. Select any $s=\min(k,tN)$ segments and in each write
$1/\sqrt s$ at its first entry. This produces a flat unit vector on
$D=ds$ entries. The same column can serve several distinct segments
because the scalar coefficients in $O$ are independently writable.
Consequently $h=d$, $D_k=D$, and for $k\mid D$ the extreme gain is
$\sqrt{1+(D/k-1)/\tau}$ by Appendix~\ref{app:sharp}. For an inactive
guard the exact ratio is $\sqrt{D/k}$ without divisibility, assuming
$1\leq k\leq tNd$. At $k=d$ the integer multiplier is
$\min(d,tN)$ and saturation begins at $t=\lceil d/N\rceil$ when that
many rows are available.
\end{proof}

\subsection{A basis that creates simultaneous zeros}
\label{app:zero}
\begin{proof}[Proof for the zero-only interface]
Consider one output row. Stack its $r$ head segments in group $j$ into
$A_j\in\mathbb R^{r\times d}$ and let
$\ell_j=d-\operatorname{rank}(A_j)$. Assume $r<d$.
The polytope $\ker A_j\cap[-1,1]^d$ has a vertex $a_j$ and
dimension $\ell_j>0$ in its affine span. At a vertex at least $\ell_j$
coordinates have magnitude one. Otherwise the kernel contains a nonzero
direction vanishing on those saturated coordinates, and sufficiently
small perturbations in both signs stay in the polytope. This contradicts
extremality. Thus $\|a_j\|_2^2\geq\ell_j$.

Choose an index $i_j$ such that column $i_j$ of $A_j$ has no zeros.
Complete $Q_j$ orthogonally with $Q_j e_{i_j}=a_j/\|a_j\|_2$. Column
$i_j$ of $A_j Q_j$ now vanishes in all $r$ rows. Let
\[
 L=\sum_{j=1}^G r\ell_j\geq N(d-r),\qquad
 M=\sum_{j=1}^G r\|a_j\|_2^2\geq L .
\]
Write $\|a_j\|_2/\sqrt M$ in each of those $r$ positions for each
group. The resulting unit pullback $u$ consists of $r$ copies of
$a_j^\top/\sqrt M$ per group, with $\|u\|_\infty^2\leq1/L$.
It uses $N$ prepared addresses. For $N\leq k\leq L$,
$p_k=\|u\|_{[k]}^2\leq k/L$. Equation~\eqref{eq:app-concentration}
therefore proves the worst-case lower bound
$\sqrt{1+(L/k-1)/\tau}$ against every direct $k$-entry mask in the row.
The basis depends on the original weights and designated row, while the
attaining readout and guard are allowed to depend on the resulting direction.
\end{proof}

\subsection{How many writes an arbitrary row increment needs}
\label{app:qr}
\begin{proof}[Proof of the generic write count]
Stack $s$ prescribed row increments within each group into
$D_j\in\mathbb R^{m\times d}$ with $m=sr\leq d$. This can represent
different rows or a collection of separate requested increments that
must use one common basis. Use a complete QR factorization
$D_j^\top=Q_j R_j$. Then $D_j Q_j=R_j^\top$ vanishes outside a lower
triangular $m\times m$ block. Hence $G m(m+1)/2$ entries suffice in
total. Pulling back gives exactly the specified increments and preserves
their norms.

For necessity, $D_jD_j^\top$ is invariant under the right rotation.
The joint Gram map takes values in a space of dimension $G m(m+1)/2$.
A fixed support pattern with fewer scalar entries maps to a null set
there. Indeed its polynomial Gram map is Lipschitz on each bounded cube,
and the image of a cube of lower dimension has zero volume by covering
it with successively smaller cubes. Take a countable union of cubes and
a finite union of patterns. On full-row-rank inputs the unrestricted
Gram map is a submersion. For any symmetric $Y$, the perturbation
$E=\tfrac12 Y(D_jD_j^\top)^{-1}D_j$ gives
$E D_j^\top+D_j E^\top=Y$. Locally the map is thus a coordinate
projection in smooth charts, and the preimage of the exceptional set
has measure zero by Fubini's theorem. Rank-deficient inputs themselves
form a null set since a nontrivial maximal minor must vanish there.
A countable collection of these charts covers the full-rank set. This proves necessity for Lebesgue-almost-every joint increment.
\end{proof}

For $G=2$, $r=7$, $d=64$, the count is $56$ for one generic increment
and $210$ for two under a common basis. The former enables exact
implementation of any single dense increment with a task-specific
preparation. The latter rules out generic exact implementation of two
increments with separate budgets of $64$ in the same basis. These
statements concern arbitrary target increments with overwriting allowed.
The flat extremizer and the shared-zero construction use special
increments and do not contradict the generic count.

\section{Realizing the extremal readout on attention outputs}
\label{app:probe}

\paragraph{Exact optimization over original masks.}
Take a unit vector $u$ on a row of length $p$, assume every entry is
nonzero, and put $f=\operatorname{sign}(u)/\sqrt p$. The sign is applied
entrywise. Let $H=I-(1-\tau)uu^\top$ and use normalized budget $\tau$.
For any support $S$ with $|S|=k$, the ellipsoid bound
$x_S^\top H_{SS}x_S\leq\tau$ implies the radius bound since
$H_{SS}\succeq\tau I$. Cauchy--Schwarz after applying $H_{SS}^{1/2}$
shows that the maximum of $f_S^\top x_S$ equals
$\sqrt{\tau f_S^\top H_{SS}^{-1}f_S}$, attained by a positive multiple
of $H_{SS}^{-1}f_S$ scaled to the boundary. Direct multiplication gives
\begin{align}
 H_{SS}^{-1}
 &=I+\frac{(1-\tau)u_Su_S^\top}
                {1-(1-\tau)\|u_S\|_2^2},\\
 f_S^\top H_{SS}^{-1}f_S
 &=\frac{k}{p}+
 \frac{(1-\tau)(\sum_{i\in S}|u_i|)^2}
      {p(1-(1-\tau)\sum_{i\in S}u_i^2)} .
 \label{eq:app-sign}
\end{align}
Every smaller support extends to one of size $k$. Choosing the $k$
largest magnitudes of $u$ maximizes both sums and hence the expression.
The prepared witness $u$ earns $\|u\|_1/\sqrt p$. Its score divided by
the optimal direct score is a lower bound on the best prepared gain.
This comparison is exact in the model for the direct denominator. No
optimality claim is required for the sign-objective numerator.

\paragraph{Readout construction.}
Let $X$ stack the inputs to the output projection at the measured
positions. With all other parameters frozen in the original model, the
selected output coordinate changes by $\Delta y=Xx$ across those positions.
For a prepared write, the same equality follows from the value identity
in Appendix~\ref{app:gqa}. If $X$ has full column rank, then
$X^\dagger X=I$, so for any $f$ and $H$,
\[
 \big((X^\dagger)^\top f\big)^\top\Delta y=f^\top x,\qquad
 \Delta y^\top (X^\dagger)^\top H X^\dagger\Delta y=x^\top Hx .
\]
These equalities are finite-step statements at the output of the
attention module. The rank condition cannot be omitted for arbitrary
$f$ and $H$. For example, all readouts of $Xx$ annihilate $\ker X$.

\paragraph{Checks on the selected row.}
The matrix $X$ in the experiment has 2,304 rows and 896 columns. Its
extreme singular values are approximately $640.588$ and $0.08214$,
giving a condition number near $7{,}798$. The readout uses the same
panel on which $X$ was constructed. It is sensitive to the choice of
measurement and has no out-of-sample interpretation.

For the zero-only experiment, each $7\times64$ matrix $A_j$ had rank
seven. The general bound uses $L=14\cdot57=798$. In the numerical search
we projected sign vectors onto $\ker A_j$ and scaled their maximum
absolute entry to one. This heuristic need not produce vertices.
The two attained squared lengths were $62.06735$ and $61.99129$,
both above $57$. The largest absolute residual in $A_j a_j$ was below
$6.6\cdot10^{-17}$ before normalizing the directions to unit length. The implementation explicitly sets the selected entries to zero after the rotation.
All 14 entries were nonzero in the original row. Their unit pullback
had $p_{64}\approx0.07339893$ and $\|u\|_1/\sqrt{896}\approx0.99997073$.
Equation~\eqref{eq:app-concentration} yields ratios $3.69109$ and
$10.09918$ for readout $u$ at $\tau=1$ and $1/8$.
Equation~\eqref{eq:app-sign} yields witness ratios $3.74155$ and
$10.23723$ for readout $f$. The choice of the latter readout uses the
prepared direction. These numerical checks use real activations and designed objectives.
They do not establish a guarantee for next-token prediction.

\section{Fisher protection and task-specific certificates}
\label{app:fisher}

\subsection{Local score and cost}
Let $s(u,y)=\nabla_\theta\log p_\theta(y\mid u)$ restricted to the
comparison domain, and let the predictive distribution be smooth and
positive on a finite vocabulary. Under that distribution,
$\mathbb E_y s(u,y)=0$ by differentiating $\sum_y p_\theta(y\mid u)=1$.
Differentiating twice gives
$-\mathbb E_y\nabla_\theta^2\log p_\theta(y\mid u)
=\mathbb E_y s(u,y)s(u,y)^\top$.
Taylor expansion at the reference parameters therefore gives
\[
 \mathbb E_u D_{\mathrm{KL}}(p_\theta(\cdot\mid u)
            \,\|\,p_{\theta+x}(\cdot\mid u))
 =\tfrac12 x^\top H x+o(\|x\|_2^2),\qquad
 H=\mathbb E_{u,y}s(u,y)s(u,y)^\top ,
\]
for a fixed finite context panel. A nominal KL cap $\epsilon$ corresponds
to $B=2\epsilon$ in the quadratic model. The expectation over $y$ uses
the model distribution even when the target score uses observed labels.

For a final attention output row followed only by positionwise operations, let $x$ be the row increment. Write $a_i$ for the attention feature on context
$i$ and $\xi_i=a_i^\top x$ for the change to one residual coordinate.
Let $l_{iy}$ be the derivative of logit $y$ with respect to that coordinate
at the reference point. The derivative of log probability is
$l_{iy}-\mathbb E_y l_{iy}$. Write $s_i$ for this centered derivative
at the observed token, and $I_i=\operatorname{Var}_y(l_{iy})$.
For $n$ target contexts with positive $I_i$ set
\[
 T_{i,:}=\sqrt{I_i/n}\,a_i^\top,\qquad
 c_i=s_i/\sqrt{n I_i}.
\]
Then the target gradient is $g=T^\top c$ and the target-context Fisher
is $T^\top T$. Zero-variance rows contribute zero to both quantities
and may be recorded as zero rows without changing $n$. Let $C$ be the
analogous matrix on the banking panel using its own size. A mixture
with target weight $\alpha$ has factor
\[
 L_\alpha=\begin{bmatrix}\sqrt{1-\alpha}\,C\\
                           \sqrt{\alpha}\,T\end{bmatrix},
 \qquad H=L_\alpha^\top L_\alpha .
\]

\subsection{How overlap with the guard constrains the target}
More generally, if $F=\sum_i p_i s_i s_i^\top$, $g=\sum_i p_i c_i s_i$
for vectors $s_i$, and $p_i\geq0$, weighted Cauchy--Schwarz gives
\[
 (g^\top x)^2\leq M x^\top F x,\qquad M=\sum_i p_i c_i^2.
\]
When $q=x^\top F x>0$ the slack equals
$q\sum_i p_i(c_i-(g^\top x/q)s_i^\top x)^2$ by expansion. When $q=0$,
all positive-weight terms satisfy $s_i^\top x=0$. If $H\succeq\alpha F$
for $\alpha>0$, every guarded edit has $|g^\top x|\leq\sqrt{MB/\alpha}$.
This is a statement about the score vectors represented in the guard.
A domain label alone gives no such representation.

For the specific mixture above and $0<\alpha<1$,
\[
 c^\top Tx\leq\|c\|_2\|Tx\|_2\leq\sqrt{B/\alpha}\,\|c\|_2 .
\]
For $c\ne0$ and $B>0$, equality requires and suffices that
$Cx=0$ and $Tx=\sqrt{B/\alpha}\,c/\|c\|_2$. Put
$U=[C^\top\ T^\top]^\top$ and
$w=(0,c/\|c\|_2)$ in the stacked response space. If
$w\in\operatorname{range}U$, the least-norm solution is
$\sqrt{B/\alpha}\,U^\dagger w$. Under this range condition the dense optimum attains the bound
exactly when
\[
 \alpha\geq B\|U^\dagger w\|_2^2/R^2 .
\]
If $w$ is outside the range, compactness makes the inequality strict.
At $\alpha=1$ the constraint on $Cx$ disappears. At $\alpha=0$ there
is no conclusion from this mixture argument. For $B=0$ the dense optimum
under any positive semidefinite guard is $R\|\Pi_{\ker H}g\|_2$, by
orthogonal projection. In the single-row model, $Cx=0$ and positive
information weights imply that every measured banking residual coordinate
stays unchanged, even for finite steps. Unmeasured contexts can still
change.

\subsection{Bounds over all masks}
\label{app:dual}
For $H=L^\top L$ and any vector $y$ in the response space,
\begin{align}
 g^\top x
 &=(g-L^\top y)^\top x+y^\top Lx \nonumber\\
 &\leq R\|g-L^\top y\|_{[k]}+\sqrt B\,\|y\|_2
 \label{eq:app-dual}
\end{align}
for every feasible direct edit, by two applications of Cauchy--Schwarz.
This gives a valid upper bound for every candidate $y$, regardless of how
the numerical search terminates. For a fixed orthogonal preparation with
pullback $P$, replace $(g,L)$ by $(P^\top g,LP)$. A dense bound uses the
full Euclidean norm in place of the top-$k$ norm.

For a chosen support $S$, write $A=L_S^\top L_S$ and $b=g_S$.
When $R,B>0$, the origin is strictly feasible and the fixed-support
problem is convex after negating the objective. Optimality is characterized
by feasibility and nonnegative multipliers $\lambda,\mu$ with
\[
 b=\lambda x_S+\mu A x_S,\qquad
 \lambda(\|x_S\|_2^2-R^2)=
 \mu(x_S^\top A x_S-B)=0.
\]
Sufficiency follows directly by taking the inner product with any
feasible displacement and applying Cauchy--Schwarz in both forms.
For $\lambda>0$ the direction is
$(I+(\mu/\lambda)A)^{-1}b$. For $b\ne0$ and a fixed norm, its cost decreases weakly with
$\mu/\lambda$. In an eigenbasis of $A$ the cost per unit squared norm
is the weighted mean of eigenvalues $\eta_i$ with weights proportional to
$b_i^2/(1+t\eta_i)^2$ for $t=\mu/\lambda$. Its derivative is minus twice
the weighted covariance of $\eta_i$ and $\eta_i/(1+t\eta_i)$, which is
nonnegative before multiplication by $-2$ because both sequences are
increasing. For $\lambda=0$ and $b\ne0$ the minimum-norm optimizer is a
multiple of $A^\dagger b$ when $b$ belongs to the range and the scaled
solution fits the radius.

Taking the full support and $y=\mu Lx$ in \eqref{eq:app-dual} gives
equality with the dense optimum under the multiplier conditions. In the
Qwen comparison, the QR construction can implement the dense solution
for each request separately. The fixed-basis and direct solvers instead
supply feasible lower bounds from selected masks and upper bounds from
\eqref{eq:app-dual}. For positive brackets $V_i\in[l_i,u_i]$,
the ratio lies in $[l_1/u_0,u_1/l_0]$. These are analytic inequalities
evaluated in floating point. They certify the local model subject to
numerical accuracy, without certifying the exact nonlinear optimum.

\section{Strict preservation and finite steps}\label{app:limits}
\paragraph{Strict preservation.}
At $B=0$, suppose the original and prepared sets are centrally symmetric,
bounded and nested with $A_0\subseteq A_1$, as for continuous linear pullbacks including identity.
A finite uniform linear factor exists exactly when their spans agree.
Otherwise the orthogonal projection of a prepared vector onto the
orthogonal complement of the direct span can serve as a target with
positive prepared value and zero direct value. Conversely, a basis of the
common span selected from the direct set, together with its negatives,
has a convex hull containing a relative ball about zero. This ball covers
the prepared set after finite dilation. The zero-dimensional case is
immediate. Apply \eqref{eq:app-hulls}.

\paragraph{Finite steps.}
Suppose the pullbacks are exact,
and on the entire radius ball the true score and cost differ from their
linear and quadratic models by at most $\delta$ and $\eta$ respectively.
Write $V_i^{\mathrm{true}}(B)$ for the corresponding optimal true scores.
Assume $B+\eta>0$ and $B\ge0$. Let $C(b)$ denote the theorem's upper factor evaluated at positive
budget $b$, with one support bound valid throughout the ball. Then
\[
 V_1^{\mathrm{true}}(B)
 \leq \delta+C(B+\eta)
       \bigl(V_0^{\mathrm{true}}(B+2\eta)+\delta\bigr).
\]
Indeed a feasible true prepared edit is feasible locally at $B+\eta$,
and every direct edit feasible locally at $B+\eta$ is truly feasible at
$B+2\eta$. Apply the local comparison between these two inclusions.
A numerical finite-step guarantee requires independent bounds on the
two remainders. The local factor alone need not hold at equal true cost.

\section{Experimental protocol and checks}\label{app:experiments}

\subsection{Graph passes and checkpoints}
The 22 checkpoint tests apply a fixed policy to archived small models in evaluation mode. The language models are four-block, width-64 transformers with tied input and output weights, rotary positions and four query heads sharing two value projections. Each of the seven checkpoints uses a different group size for the final RMS normalization gain. The vision models are six small ViTs and six residual convolutional networks. Three two-block diffusion transformers have two heads of width 24. These trials test architectural rules on specific tensors. They provide neither training-seed uncertainty for a downstream task nor an ordering of the model families. The replication scripts load the archived weights directly.

\begin{center}
\begin{tabular}{@{}lrrrrrrr@{}}
\toprule
Final gain group size &1&2&4&8&16&32&64\\
\midrule
Writable entries&1,024&1,056&1,120&1,248&1,504&2,016&3,040\\
Maximum block size&16&32&64&128&256&512&1,024\\
Sum of largest 64 blocks&1,024&2,048&2,304&2,816&3,840&7,680&15,360\\
\(m_{64}\)&16&32&36&44&60&120&240\\
\bottomrule
\end{tabular}
\end{center}

The \texttt{Plan} pass traces an example, associates addresses with physical tensors, and stores axis transformations with their allowed channel partitions. Where possible it exposes zeros by QR on a reference slice. The attention rule for rotary query/key pairs treats each allowed plane separately. The residual-stream rule checks all recognized users. Unrecognized occurrences of parameter sharing can invalidate a proposed transformation and are rejected. \texttt{ChainPlan} allows overwrites along isolated affine chains. \texttt{HeadPlan} instead exposes selected full attention output rows. A zero count from a particular pass states that it offered no entries. It excludes no additional equivalences. For the convolutional chain the comparison includes biases in both representations.

We check a baseline forward pass and two deterministic finite changes per checkpoint, with perturbation norms \(0.1\) and \(0.37\) on nonempty interfaces. The audit compares the prepared model with the original model plus the mapped change. It also checks norms. Factorwise column correlations give a separate check of isometry on the active addresses. Counting numerical nonzeros is sensitive to roundoff. Symbolic block sizes alone supply the graph upper bound. The numerical lower checks witness agreement in the implementation and do not establish exact algebraic nonvanishing. The archive includes the traced graphs, a histogram for each policy, and the threshold checks in \texttt{certify.py}.

\subsection{Two uses of the Qwen row}
We use Qwen2.5-0.5B base \citep{qwen25}, revision
\href{https://huggingface.co/Qwen/Qwen2.5-0.5B/tree/060db6499f32faf8b98477b0a26969ef7d8b9987}{\texttt{060db6499f32faf8b98477b0a26969ef7d8b9987}}.
The replication code checks the SHA-256 digest of the weight file. The study uses last-layer output projection row 800, selected using the three support panels. Thus even the fixed-basis experiment uses a task-informed location. Two distinct tests share this row.

\paragraph{Constructed observables.}
The graph experiment loads projections from the model into an explicit FX-compatible attention module. A float64 attention computation uses hidden states from a float32 eager forward pass. The design uses 192 banking windows, including 64 windows from the first audit. Its readout is fit and evaluated on exactly the same activations. This is a numerical witness. It has no independent evaluation set. For the zero-only search we draw 16,384 sign vectors for each of two groups with seeds 717 and 718. Up to 12 sign-flip sweeps reduce the row-space projection before we project into the kernel, normalize each nonzero vector by its largest absolute entry, and select the largest squared norm. The observed squared norms are 62.0674 and 61.9913. The rigorous vertex argument does not require this heuristic to succeed. An independent check of an unrestricted write on eight windows found maximum full-model logit discrepancies of \(7.63\cdot10^{-6}\) before the edit and between equivalent implementations of the edit in float32. These logit checks do not test the constructed gain on natural targets.

\paragraph{Likelihood and preservation.}
We use a 12-token input and the observed thirteenth token per window. Seed 158 fixes the original window sampling. Exact input sequences are deduplicated. The replication archive includes the 640 windows in the main panels and a further 128 banking windows for the final check. We compute the conditional information by summing over all 151,936 model logits, without sampling labels. The model's stored BF16 weights are expanded for a float32 forward pass and the cached suffix calculations use float64 with a float32 product for the finite change in vocabulary logits. The local solution and the physical implementation are checked separately. The QR reconstruction tests on cached inputs have maximum discrepancies below \(10^{-12}\) in float64. The suffix is replayed with the equivalent dense increment. This comparison does not include rounding a rewritten checkpoint back to BF16.

\paragraph{Optimization.}
We use an SVD of each restricted design and a scalar multiplier search for the radius and cost constraints. For direct and fixed PCA masks, the search considers the top 64 magnitudes of the gradient, the dense solution, and a dual residual. It also grows masks with ridge parameters \(10^{-3},10^{-2},10^{-1},1,10,100\), refitting each candidate under both constraints. L-BFGS-B, with at most 800 iterations, searches for the dual vector in \eqref{eq:dual}. The upper bound does not require a global minimizer. The archived calculation checks feasible and dual scores for the two masks and the dense optimum across all six target and guard pairs. The largest absolute discrepancy in the dense primal and dual scores is \(1.14\cdot10^{-16}\). This is a floating-point diagnostic.

\paragraph{Replay and reuse of data.}
The bank-only procedures did not meet the first independent banking audit on average. With \(D_{\rm audit}\) measured separately for each step, we scaled that step by
\[
 \sqrt{0.99}\min\{1,\sqrt{10^{-5}/D_{\rm audit}}\}
\]
and froze it before evaluating a new banking panel. The original audit is now recalibration data. The target queries are reused. The table below expands Table~\ref{tab:replay}. Gain is the change in mean log probability in millinats per target token. KL is the mean from the original model to the edited model, in micronats per fresh banking context.
\begin{center}
\begin{tabular}{@{}lrrrrrr@{}}
\toprule
 &\multicolumn{2}{c}{Direct}&\multicolumn{2}{c}{Fixed PCA}&\multicolumn{2}{c}{Adaptive QR}\\
\cmidrule(lr){2-3}\cmidrule(lr){4-5}\cmidrule(lr){6-7}
Target & Gain & KL & Gain & KL & Gain & KL\\
\midrule
News&0.180&7.503&0.502&7.418&0.767&7.293\\
Reviews&$-0.094$&9.685&0.324&11.953&0.259&8.344\\
Emotion&0.031&8.415&$-0.091$&9.653&1.114&9.691\\
\bottomrule
\end{tabular}
\end{center}
A paired within-task bootstrap with 10,000 resamples (seed 895) gives descriptive 95\% percentile intervals of \([0.157,1.207]\) for QR minus direct and \([-0.154,0.560]\) for PCA minus direct in millinats. This resamples the 96 target contexts within each task, keeping the three requests equally weighted. It conditions on the location, support sets, chosen methods, and checkpoint. It cannot measure uncertainty across these choices or remove the effects of previous inspection.

\subsection{Paired composition study}\label{app:paired}

\paragraph{Location and task selection.}
We use output projection rows \(0,56,\ldots,840\) at each of the 24 blocks. Row 800 is cached separately for comparison with the earlier selected-row experiment and is excluded from the paired summary. The three requests are next-token log probability on news, reviews and emotion text, each with 32 support contexts. The comparison reuses the original token panels. Since one example contributes to many measurements, the 5,376 sites and their three targets are repeated measurements on the same model. We do not treat them as independent training runs or give model-population confidence intervals.

For each task, backpropagation through the full float32 network supplies the gradient \(g\in\mathbb R^{64}\) for one row fragment. The backward pass sums contributions over all 12 positions. Earlier positions can influence the last prediction through subsequent attention layers. The protection measurement is deliberately simpler. It uses the change at the final input position in the selected scalar projection output. At the edited layer this is an exact linear response in real arithmetic because no upstream activation changes. It cannot guarantee small KL downstream. For the six support and query panels the final-layer row-800 gradient differs from the independent suffix calculation by less than \(0.001\) in relative norm.

\paragraph{Matched budgets and calibration.}
At each site let \(X\) contain the original head features at the final position on 128 banking inputs, divided by \(\sqrt{128}\). Let \(T\) use the same scaling on the 128 audit inputs. The original 64 coefficients are \(\beta\). We set
\[
 R=0.25\|\beta\|,\qquad B=\gamma\|X\beta\|^2,\qquad \gamma=0.10 .
\]
We require both the initial and final calibration errors to fit \(B\). Both policies use the same absolute \(B\) for a site, including on the audit. The prepared checkpoint can differ by more than \(R\) in weight norm. Only the refill pays the step radius. We apply the same linear target approximation around the original model throughout. This defines an affine surrogate for the total effect, with a separate term for preparation. It does not estimate the gradient at a new nonlinear checkpoint.

For the PCA policy we pool the uncentered second moments of the seven heads sharing each value projection on the calibration inputs. The eigenvectors in increasing order form \(Q\). This ordering deliberately prioritizes low response energy. The common rotation of all value and output blocks in that group preserves the unedited attention output. Thereafter only the indicated row fragment is modified. With \(XQ=[K\ U]\) up to a column permutation and \(Q=[Q_K\ Q_U]\), write \(w=Q_U^\top\beta\). The physical preparation increment is \(\delta=Q_KK^\dagger Uw-Q_Uw\) and \(e=-X\delta\). The subsequent increment is \(x=Q_Uz\). The two measured losses are \(\|X(\delta+x)\|^2\) and \(\|T(\delta+x)\|^2\). All pseudoinverse and constrained optimization computations use float64. Each site is a separate hypothetical edit. Simultaneous multi-site deployment would have to account for cross terms between sites.

\paragraph{Exact optimization on a fixed set of refill addresses.}
For an initially feasible site let \(v=z/R\), \(M=R^2 U^\top U/B\), \(b=RU^\top e/B\), \(q=\|e\|^2/B\) and \(c=Q_U^\top g\). The objective is \(R c^\top v\) with \(\|v\|^2\le1\) and \(v^\top Mv-2b^\top v+q\le1\). Here \(M\) is positive definite in the tested designs and \(c\ne0\). For \(t\in[0,1]\), the convex combination of the two constraints defines a containing ellipsoid. Write
\[
 F_t=(1-t)I+tM,\qquad a_t=t F_t^{-1}b,\qquad
 v_t=a_t+\sqrt{\frac{1-tq+a_t^\top F_t a_t}{c^\top F_t^{-1}c}}F_t^{-1}c .
\]
Completing the square shows that \(v_t\) maximizes the linear score on this ellipsoid. If \(v_0\) or \(v_1\) satisfies both constraints, it is optimal. Otherwise the difference between the second and first costs at \(v_t\) is continuous and has opposite signs at the endpoints. Bisection finds a zero, at which both constraints are tight. The containing ellipsoid then provides a matching upper bound. We use 48 bisection steps and verify feasibility to \(10^{-7}\) in normalized squared cost. The argument gives the exact fixed-address optimum in real arithmetic. No claim of global optimality over preparations or masks is required.

\paragraph{Sensitivity and random rotations.}
The main comparison uses a common site set within each pair of methods. The preparation counts cover all 5,376 sites. Means use sites feasible at preparation under both policies, weighted equally across the three task gradients. Audit success is the fraction of those final writes with squared discrepancy at most \(B\) on \(T\), with no recalibration. The outer budgets are sensitivity checks.
\begin{center}
\begin{tabular}{@{}lrrr rrrr@{}}
\toprule
 & \multicolumn{3}{c}{Initially feasible sites} & \multicolumn{2}{c}{Mean write value} &\multicolumn{2}{c}{Audit success}\\
\cmidrule(lr){2-4}\cmidrule(lr){5-6}\cmidrule(lr){7-8}
\(\gamma\) & Original & PCA & Both & Original & PCA & Original & PCA\\
\midrule
0.05 &3,249&5,095&3,222&0.326&0.288&6.0\%&37.1\%\\
0.10 &4,879&5,367&4,874&0.387&0.315&9.7\%&53.9\%\\
0.20 &5,360&5,376&5,360&0.427&0.321&25.4\%&81.9\%\\
\bottomrule
\end{tabular}
\end{center}
At \(\gamma=0.10\), median initial costs as fractions of \(B\) were \(0.397\) and \(0.150\) for original and PCA bases, respectively. On the audit inputs these medians were \(1.812\) and \(0.819\). Mean values of \(g^\top x/(R\|g\|)\) within the matched sample were \(0.400\) and \(0.341\) on news, \(0.383\) and \(0.319\) on reviews, and \(0.380\) and \(0.285\) on emotion. The denominator is the unrestricted dense optimum with the same radius and no guard. In raw millinats the mean predicted incremental effects were \(0.324\) and \(0.263\). With the selected writes fixed, the mean directional derivatives on the corresponding 96 query contexts per domain were only \(0.00594\) and \(0.00165\) millinats. This large reduction cautions against using the support gradient as an estimate of transfer.

For a control we also factor an independent Gaussian matrix by QR in each block and KV group, using seed \(2718+2\ell+j\) for zero-based block \(\ell\) and group \(j\). At the central budget, all three methods are initially feasible at 4,588 sites. Their mean normalized values are \(0.387\), \(0.310\), \(0.399\) and their audit pass rates are \(10.3\%\), \(56.1\%\), \(7.3\%\) in original, PCA and random bases. The random rotation has the same nominal support as PCA. This control illustrates the distinction between support and alignment. We use one random basis per group and do not estimate random-seed uncertainty.

\subsection{Within-basis and adaptive controls}\label{app:mechanism}
For Table~\ref{tab:mechanism}, the original and random bases use coordinate order and the pooled PCA basis uses increasing eigenvalue. Each candidate is refit from scratch on the complement of its own mask. The comparisons share contexts, sites, and masks. The common feasibility filter emphasizes pairs that avoid high-energy PCA directions. The estimates are descriptive contrasts. We use the same random draw as in Appendix~\ref{app:paired}. The unfiltered comparison of extremes uses all 5,376 sites and drops the guard only to measure alignment. The figures below show how selection and weighting affect the mean difference in normalized guarded value.
\begin{center}
\begin{tabular}{@{}lrrr@{}}
\toprule
Averaging rule & Original & Random & PCA\\
\midrule
Shared feasible pairs, equal pair weights & $+0.00215$ & $+0.00842$ & $-0.03639$\\
Shared feasible pairs, equal site weights & $+0.00621$ & $+0.01183$ & $-0.03349$\\
All feasible pairs within each basis & $+0.00859$ & $+0.01331$ & $-0.03389$\\
\bottomrule
\end{tabular}
\end{center}
The third row uses 26,974 original, 27,480 random and 13,441 PCA pairs. Within the shared pairs, the sign in the first row also holds separately in each of the three domains. For the original comparison of the first 16 coordinates on the 4,874 sites feasible in both bases, PCA minus original alignment is \(-0.15722\) and guard relief is \(+0.08468\), yielding \(-0.07254\). These are exact accounting identities for differences of observed means up to rounding, with no causal independence assumption.

\paragraph{Interleaving control.} When comparing the two PCA groupings on their shared feasible pairs, the alignment differences are \(-0.11115\) and \(-0.03024\) and the reductions in guard penalty are \(0.07475\) and \(0.03309\) for contiguous and interleaved ranks. The guarded differences change sign separately in all three domains. For a further sensitivity check require all four policies to be feasible on each index pair. This stricter filter leaves 8,375 pairs at 3,058 sites. Mean guarded contrasts are \(-0.00303\) (original), \(+0.00508\) (random), \(-0.03727\) (contiguous PCA) and \(+0.00228\) (interleaved PCA). In particular, the near-zero original contrast changes sign with the selected population. None of these comparisons identifies the causal effect of changing cost alone, since changing a mask also changes directions.

\paragraph{Directional tests.}
For each isolated head and row, use the SVD \(X=U D V^\top\) on the calibration panel with factor \(F=DV^\top\). The largest observed design condition number was 3,230.4. We verify positive singular values, compute the optimum for \(x_*\) from Proposition~\ref{prop:twoslot}, and independently solve the normal equations for the minimum-change compensator constrained by the one or two constructed axes. The maximum absolute discrepancy of recalculated initial and final costs divided by \(B\) was below \(9\cdot10^{-10}\). The closest computed initial or final cost ratio to the cutoff 1 was more than \(1.7\cdot10^{-5}\) away. These are numerical diagnostics. No transformed checkpoint is quantized or evaluated end to end here.
\begin{center}
\begin{tabular}{@{}lrrr@{}}
\toprule
Target & Initial feasible & One cleared slot & Up to two cleared slots\\
\midrule
News & 5,376 & 1,512 & 2,967\\
Reviews & 5,376 & 1,367 & 2,733\\
Emotion & 5,376 & 890 & 2,257\\
\midrule
All & 16,128 & 3,769 & 7,957\\
\bottomrule
\end{tabular}
\end{center}
Median \(c(g)/B\) was 0.0120. Across the 7,957 feasible two-slot tests we choose the preparation minimizing final damage. The median \(\|d\|/\|\beta\|\) was 0.339 and the median total linear score \(g^\top(x_*-d)/(R\|g\|)\) was 0.965. The total was nonpositive in 136 one-slot cases and in 89 cases requiring a second slot. We independently computed \(1-g^\top\beta/(R\|g\|)\) from the cached gradients and original weights. Across all 16,128 requests, its maximum absolute discrepancy from the normalized scores of the two constructions was below \(2\cdot10^{-14}\), including candidates that failed the final guard. The identity holds before testing feasibility. Each constructed basis can be completed to a rotation shared by the group. We evaluate one row fragment analytically per intervention. A fresh rotation can be chosen for each such intervention. A single prepared checkpoint need not realize these directions together.

\clearpage
\section{Formal verification and boundaries}\label{app:lean}
We checked twelve modules with Lean 4.22.0, Mathlib v4.22.0 and \texttt{lean -{}-trust=0}. The accompanying Lean sources include the verification script and its 30 axiom reports in \texttt{verification.txt}. Each lists only \texttt{propext}, \texttt{Classical.choice} and \texttt{Quot.sound}. No proof uses an admission.

\begin{center}
\small
\begin{tabular}{@{}lp{.78\linewidth}@{}}
\toprule
Module & Checked statement and input supplied by the paper\\
\midrule
\texttt{Schur.lean} & \texttt{write\_cost} expands the residual after writing. \texttt{least\_cost} assumes orthogonality to additional compensation. \texttt{both\_signs} and \texttt{symmetric\_budget} establish the two-sign test and its necessary budget. The projector and pseudoinverse identities are analytic inputs.\\[3pt]
\texttt{Direction.lean} & \texttt{cost\_bound} and \texttt{line\_attains} check the price inequality and equality in whitened coordinates. \texttt{two\_directions} checks orthogonality to all linear combinations of the two directions. \texttt{total\_score} proves the net score identity given the zero constraint and a nonzero multiple of the gradient.\\[3pt]
\texttt{Gain.lean} & \texttt{sharp\_upper} treats the normalized disjoint-piece model with a Gram factor for the discount \(I-H\). It bounds the squared score, including when the direct value is zero. Additional lemmas check flat-mask bounds and equality witnesses.\\[3pt]
\texttt{Lossy.lean} & \texttt{shifted\_trace} and \texttt{shifted\_upper} prove the compressed scaled comparison in Theorem~\ref{thm:gain}, given the squared norm and unshifted cost bounds. The projection producing \(B_{\rm eff}\) is an analytic input.\\[3pt]
\texttt{Coverage.lean} & \texttt{budget} counts finite unions given a support inclusion. \texttt{bridge} uses a supplied threshold and packed partition to invoke the compressed inequality. Two concrete arithmetic instances check the Qwen row and shared-gain example.\\[3pt]
\texttt{Fisher.lean} & \texttt{coupled}, \texttt{zero\_score}, \texttt{mixture\_bound} and \texttt{residual\_identity} treat weighted finite score sums under the specified factorization.\\
\bottomrule
\end{tabular}
\end{center}
\paragraph{Optimal shared subspace (Proposition~\ref{prop:sharedprice}).}
The other six modules prove \eqref{eq:sharedprice}. In \texttt{Shared.lean}, \texttt{equation18} establishes both equalities and \texttt{optimal\_shared} gives a single projector attaining both maxima. We assume integrable coordinate products of the task gradient on a probability space. The proof derives the maximum refill score, takes its squared expectation, and verifies the sufficient condition for an inactive final guard.

The formal proof uses a different argument for spectral duality. It relaxes projectors to symmetric matrices \(0\preceq X\preceq I\) of trace \(k\). Exactness also follows from the extreme-point rank bound of \citet[Theorem~1.8]{fairpca}. With one extra constraint the rank on the trace-\(k\) face is at most \(k\) at every extreme point, which forces a projector. The Lean proof establishes this case directly. At a nonprojector, at least two eigenvalues lie strictly between zero and one. A perturbation in their plane preserves both trace and initial cost in either direction, so an extreme maximizer is a projector. The spectral maximum and a supporting slope argument give the infimum, including at \(C=0\). The accompanying README maps the five supporting modules to these steps.

\paragraph{Scope.}
The change of metric, least-squares optimality, two-slot reduction, scalar minimization, network identities, shifted equality example, fractional bound and QR necessity rely on the written proofs. The Lean checks do not cover the graph compiler, numerical calculations or generalization.

\end{document}